\pdfoutput=1
\documentclass[letterpaper,journal]{IEEEtran}
\makeatletter
\renewcommand{\LARGE}{\@setfontsize{\LARGE}{18}{20pt}}
\renewcommand{\huge}{\@setfontsize{\huge}{18}{24pt}}
\renewcommand{\Huge}{\@setfontsize{\Huge}{18}{28pt}}
\makeatother
\ifdefined\pdfsuppressptexinfo\pdfsuppressptexinfo=-1\relax\fi
\usepackage{amsfonts}
\usepackage{amsmath, amssymb}
\usepackage{mathtools}
\usepackage{amsthm}

\usepackage{algorithmic}
\usepackage{algorithm}
\usepackage{array}
\usepackage[caption=false,font=normalsize,labelfont=sf,textfont=sf]{subfig}
\usepackage{textcomp}
\usepackage{stfloats}
\usepackage{url}
\usepackage{verbatim}
\usepackage{graphicx}
\makeatletter
\newcommand{\PFOarrowfigure}[1]{%
  \begingroup
  \ifdefined\Gread@transgroupfalse
    \let\Gread@transgrouptrue\Gread@transgroupfalse
  \fi
  \includegraphics[width=\textwidth]{#1}%
  \endgroup}
\makeatother
\usepackage{cite}
\usepackage{booktabs}
\usepackage{colortbl}
\usepackage{xcolor}
\usepackage{pifont}
\newcommand{\xmark}{\ding{55}}%
\usepackage[colorlinks=true,allcolors=black]{hyperref}
\usepackage{multirow}
\usepackage{tabularx}
\usepackage{ragged2e}
\usepackage{placeins}
\usepackage{afterpage}
\usepackage{xspace}

\makeatletter
\g@addto@macro\normalsize{%
  \setlength\abovedisplayskip{5pt plus 1pt minus 2pt}%
  \setlength\belowdisplayskip{5pt plus 1pt minus 2pt}%
  \setlength\abovedisplayshortskip{3pt plus 1pt}%
  \setlength\belowdisplayshortskip{3pt plus 1pt}%
}
\makeatother

\newcommand{\opname}[1]{\textup{\textsc{#1}}}
\newcolumntype{g}{>{\columncolor{gray!20}}c}
\newcolumntype{Y}{>{\RaggedRight\arraybackslash}X}
\newcolumntype{P}[1]{>{\RaggedRight\arraybackslash}p{#1}}
\newcolumntype{Z}[1]{>{\hsize=#1\hsize\linewidth=\hsize\RaggedRight\arraybackslash}X}
\newcommand{\bibdoi}[1]{doi: \href{https://doi.org/#1}{\nolinkurl{#1}}}
\AddToHook{env/thebibliography/begin}{\ifdefined\pdfoutput\fontencoding{T1}\selectfont\fi}
\hypersetup{
  pdftitle={Phase-Frame-Object: Pre-Execution Screening for One-Shot Imitation Learning in Robotic Manipulation},
  pdfauthor={Xiaoshuai Chen, Wei Chen, Dongmyoung Lee, Rui Zong, Jingqi Jiang, Nicolas Rojas, Petar Kormushev}
}
\begin{document}
\AddToHookNext{shipout/foreground}{%
  \put(0,-765){\makebox[\paperwidth][c]{\normalfont\fontsize{7.3}{9}\selectfont
    This work has been submitted to the IEEE for possible publication.
    Copyright may be transferred without notice, after which this version may no longer be accessible.}}%
}

\title{Phase-Frame-Object: Pre-Execution Screening for One-Shot Imitation Learning in Robotic Manipulation}

\author{Xiaoshuai~Chen$^{1}$, Wei~Chen$^{1}$, Dongmyoung~Lee$^{1}$, Rui~Zong$^{1}$, Jingqi~Jiang$^{2}$,
  Nicolas~Rojas$^{3}$,~\IEEEmembership{Member,~IEEE}, and~Petar~Kormushev$^{1}$,~\IEEEmembership{Member,~IEEE}%
  \thanks{$^{1}$Xiaoshuai Chen, Wei Chen, Dongmyoung Lee, Rui Zong, and Petar Kormushev are with the Robot Intelligence Lab, Dyson School of Design Engineering, Imperial College London, 25 Exhibition Road, London SW7 2DB, U.K.
    (\{c.xiaoshuai19, w.chen21, rui.zong21, p.kormushev\}@imperial.ac.uk, d.lee20@alumni.imperial.ac.uk).}%
  \thanks{$^{2}$Jingqi Jiang is with I-X and the Department of Electrical and Electronic Engineering, Imperial College London, London SW7 2AZ, U.K.
    (j.jiang23@imperial.ac.uk).}%
  \thanks{$^{3}$Nicolas Rojas is with the Robotics and AI Institute, Cambridge, MA 02142 USA
    (n.rojas@ieee.org).}}%
\markboth{Phase-Frame-Object: Pre-Execution Screening for One-Shot Imitation Learning in Robotic Manipulation}{Chen \MakeLowercase{\textit{et al.}}: Phase-Frame-Object: Pre-Execution Screening for One-Shot Imitation Learning in Robotic Manipulation}
\maketitle

\begin{abstract}
One-shot imitation transfers a skill from a single demonstration to a new scene with different object poses. In object-centric transfer, the system estimates the boundaries of the demonstrated contact phases, the scene-to-robot frame transform, and the object and its pose for each phase. These estimates determine the trajectory. After contact, their errors are coupled with disturbances such as slip, so deviations do not reliably indicate which estimate was wrong. We therefore present \emph{Phase-Frame-Object} (PFO), which checks temporal phase segmentation, frame alignment, and object binding before execution. The checks return dimensionless slacks, each zero at its acceptance boundary. PFO executes when their soft minimum is nonnegative, without per-deployment calibration. After a rejection, the slacks select the module to retry and the soft minimum ranks candidate object poses. On 451 real-world rollouts from seven multi-phase tasks, PFO predicted failure before motion with a mean AUROC of 0.969 and accepted 72.2\% of rollouts on average, reducing the failure rate from 29.2\% to 4.5\%. With slack-directed re-binding, PFO accepted 82.3\% on average at a 4.0\% failure rate. Using one tenth of the time budget, PFO found acceptable bindings for nearly as many rejected rollouts as random restarts across all roles.
\end{abstract}


\afterpage{\begin{figure}[!t]
\centering
\includegraphics[width=\columnwidth]{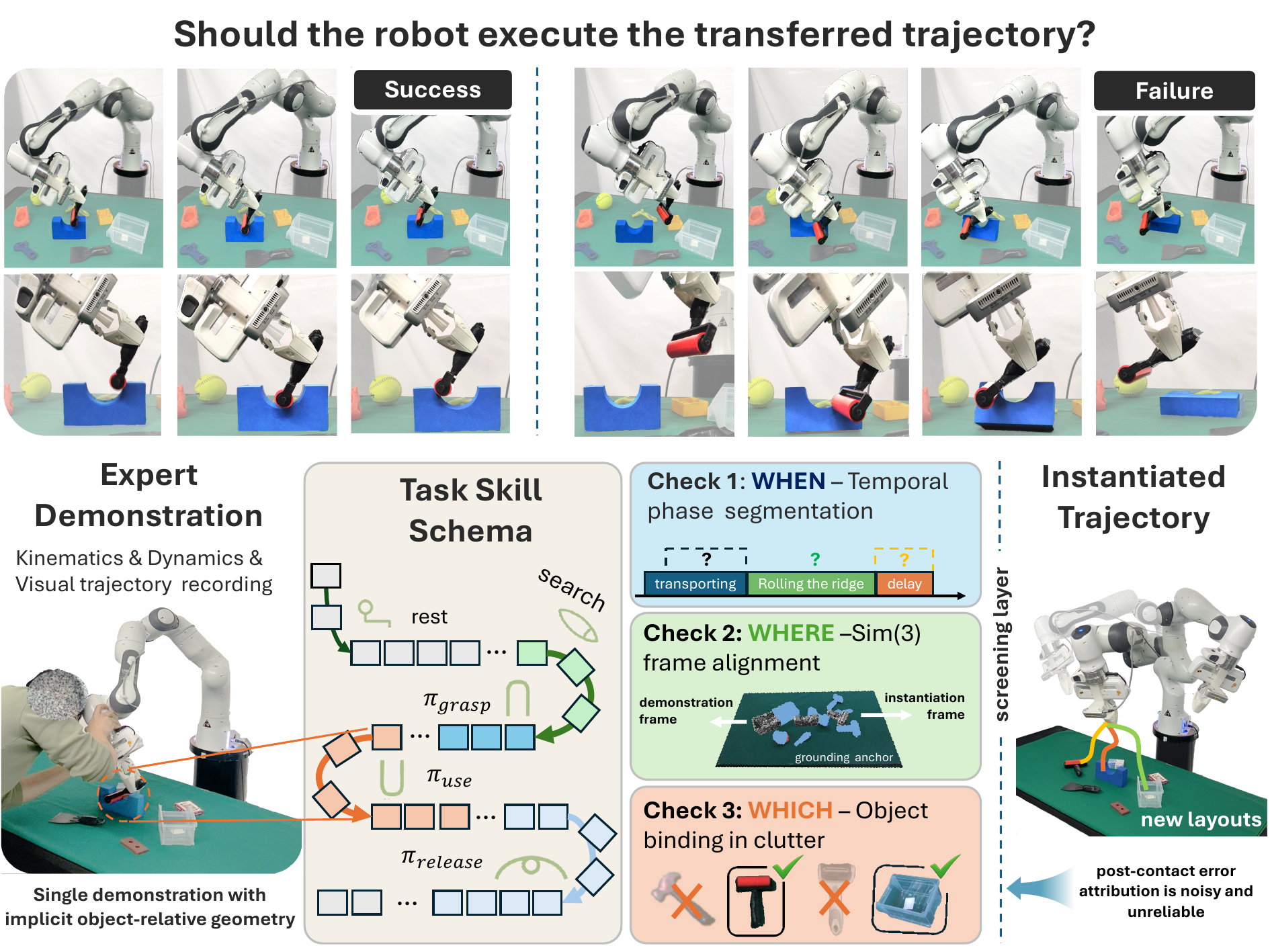}
\caption{\textbf{Pre-execution screening in object-centric one-shot imitation.} The top rows show successful (left) and failed (right) rollouts of the rolling task. Below, PFO checks phase segmentation (when), frame alignment (where), and object binding (which object and pose to use for each contact phase).}
\label{fig:hook}
\end{figure}}
\section{Introduction}

\IEEEPARstart{F}{or} decades, industrial automation has achieved reliable robotic manipulation in welding and assembly lines~\cite{hagele2016industrial}. That reliability comes from engineering and programming: parts are held in fixtures inside a calibrated workcell, and a trajectory programmed once at setup is repeated in production~\cite{peng2021assembly}. Adapting this setup to a new part or task can require new fixtures and reprogramming. Learning from demonstrations reduces the need to program the motion explicitly: a policy is trained to adapt the motion to the scene~\cite{zhao2023learning,chi2023diffusion,chi2024umi}. Training on diverse demonstrations can support generalization to new objects and scenes~\cite{rt2,kim2024openvla,black2024pi0}. The reliability of a learned policy depends in part on how well the demonstrations cover the scenes it encounters. Collecting demonstrations across a wide range of scenes can require substantial effort.

Many tasks have neither an engineered workcell that keeps the scene fixed nor a dataset of demonstrations large enough to train a policy. Yet humans are efficient learners: a person can learn a manipulation task by watching it performed once and carry it out in a new situation. When an attempt fails, the person can often identify which part of the task was performed incorrectly and correct only that part. In one-shot imitation, a robot learns a skill from a single demonstration rather than a large dataset~\cite{biza2023interaction,heppert2024ditto,vitiello2023oneshot,chen2025tbbf}. The demonstration records how the task is performed in the original scene. An object-centric one-shot system adapts the demonstrated motion to the new scene. To do so, the system estimates when the contact phases begin and end in the demonstration~\cite{chen2025tbbf,dessalene2023therbligs}, how the new scene's coordinates map to the robot frame~\cite{vitiello2023oneshot}, and which object and pose to use for each phase~\cite{biza2023interaction}. Before the arm moves, these estimates determine the \emph{instantiation}: a single trajectory for that scene. Errors in these estimates jointly affect the robot's motion relative to the object, but small deviations need not prevent task completion. We study how to decide whether to execute this trajectory and which estimate to correct after a rejection.

After the gripper contacts the object, deviations in the executed trajectory can arise from instantiation error as well as contact-induced disturbances, such as slip or force-control error~\cite{nazari2023slip,gierlak2021contact}. These deviations do not reliably indicate which estimate was wrong. Before the robot moves, we check each estimate using its own evidence. The checks support the execution decision and indicate which estimate to correct when an instantiation is rejected. A person can identify what to correct after a failed attempt; the robot can do so before execution. Fig.~\ref{fig:hook} illustrates the three checks.

Runtime monitors act during execution~\cite{romer2025fiper,xu2025faildetect,agia2025sentinel}. Before execution, Interaction Warping and DITTO check motion feasibility~\cite{biza2023interaction,heppert2024ditto}, but a feasible trajectory can still be based on an incorrect estimate. MAGIC tests the complete transferred trajectory in simulation~\cite{liu2025magic}. Other methods check registration results~\cite{huang2025matchpolicy} or pose updates~\cite{hu2026reliability}. Schneider et al.~\cite{schneider2026tracing} identify error sources in pose estimation and use this information to select a correction. In object-centric transfer, phase segmentation and frame alignment also determine the trajectory and may need to be corrected after a rejection.

We therefore introduce \emph{Phase-Frame-Object} (PFO), which screens the transferred instantiation before execution (Fig.~\ref{fig:methods_pipeline}). P-Parser evaluates phase segmentation (when), F-Linker evaluates robot-frame alignment (where), and O-Binder evaluates object binding (which). Each module returns a signed, dimensionless \emph{slack} that is zero at its own fixed acceptance boundary, so that check values in different units can be compared. Our contribution is a screening and recovery method that uses the module slacks to decide whether to execute, select the module to retry, and rank re-binding candidates.

\subsection*{Contributions}
We make four contributions:

\begin{itemize}
\item We show that, in object-centric one-shot transfer, instantiation errors can be screened and localized by checking each estimate using its own evidence before the robot moves. After contact, errors in these estimates are coupled with disturbances such as slip.

\item We propose an execution gate that allows limited trade-offs near the acceptance boundaries, so a slight violation need not force rejection. A sufficiently low module slack still causes rejection. The gate uses a zero threshold on the soft minimum and needs neither a per-deployment calibration set nor an extra failure classifier.

\item We validate the screen on a real robot across seven multi-phase tasks. The untrained soft minimum predicts failure before motion better than classifiers trained on the same evidence do, and its gate at zero accepts most rollouts at low risk.

\item We propose slack-directed recovery: PFO's module slacks indicate which module to retry, and the score that gates execution serves as the objective for test-time search. For re-binding, PFO updates a single object pose. With one tenth of the time budget, it finds acceptable bindings for nearly as many rejected rollouts as random restarts across all roles.

\end{itemize}

\section{Related Work}
\label{sec:related_work}

Table~\ref{tab:landscape} compares what manipulation systems expose for checking before motion, how they attribute failures, and what recovery actions follow.

\subsection{One-Shot Transfer, Task Planning, and Policy Learning}
\label{sec:rw_transfer}

Interaction Warping~\cite{biza2023interaction} deforms a category-level object model onto the observed instance and maps the demonstrated grasp and placement poses through that deformation; this transfer generalizes across instances of a category. DITTO~\cite{heppert2024ditto} instead requires no object model: it estimates the object's pose change from RGB-D correspondences and applies it to the demonstrated trajectory. Interaction Warping plans with collision checking, and DITTO checks the reachability of each grasp and the resulting trajectory. Both check the motion's feasibility rather than the estimates that produced it. Match Policy~\cite{huang2025matchpolicy} registers observed point clouds to stored demonstrations at key frames without training. In the single-camera experiments, it filters actions using a fixed threshold on mean registration fitness. NDF~\cite{simeonov2022ndf} and TAX-Pose~\cite{pan2022taxpose} generalize to new instances of a category from a few demonstrations. NDF outputs a grasp or placement pose, and TAX-Pose outputs a cross-pose; these poses are passed to a downstream motion planner.

Vitiello et al.~\cite{vitiello2023oneshot} analyze the object-centric transfer relation, applied once to the whole demonstrated trajectory. Their analysis predicts that a few degrees of error in camera calibration or object pose can reduce the average success rate to about 50\%. PFO applies the relation per contact phase, extends the analysis to phase-segmentation and object-binding errors, and checks for all of these errors before each execution.

\vspace{2pt}\noindent\textbf{Therblig-based task decomposition.}
Chen et al.~\cite{chen2025tbbf} introduced a learned Therblig classifier for long-horizon task understanding, based on the classical Therblig elements of manual work~\cite{gilbreth1924therblig} that have also been used for video understanding~\cite{dessalene2023therbligs}. The classifier predicts a Therblig label at each time step from proprioceptive features. Chen et al. applied it to tasks with new motions and object interactions. We train the classifier on the labeled training tasks (Sec.~\ref{sec:task_suite}) and keep it fixed during evaluation. P-Parser decodes the classifier's frame-level posteriors under transition and minimum-duration constraints and computes the boundary-energy margin for the phase check. In zero-shot phase parsing, P-Parser segments a demonstration of an unseen task without fine-tuning the classifier. One-shot spatial transfer uses that single demonstration to generate a trajectory for a new scene. Screening a transferred instantiation is outside the scope of Chen et al.

\vspace{2pt}\noindent\textbf{Task and motion planning.}
Task and motion planning (TAMP) combines symbolic action search with geometric feasibility checks~\cite{garrett2020pddlstream,toussaint2015logic,kaelbling2013integrated}. TAMP plans within a domain specified in advance: the operators, their preconditions, and the procedures that supply continuous parameters are given, and the search returns a sequence whose preconditions are satisfied. Sung et al.~\cite{sung2023backjumping} learn which earlier action to revisit when a plan cannot be completed. In one-shot transfer, the trajectory is derived from a single demonstration and has no preconditions to evaluate; what can be checked before motion is the evidence behind the estimates that determined it.

\begin{table*}[!t]
\caption{Interface-level comparison of pre-execution outputs, screening, attribution, and recovery.}
\label{tab:landscape}
\centering
\renewcommand{\arraystretch}{1.0}
\scriptsize
\setlength{\tabcolsep}{3pt}
\begin{tabularx}{\textwidth}{Z{1.05} Z{0.75} Z{1.60} Z{1.00} Z{0.78} Z{0.82}}
\toprule
\textbf{Method} & \textbf{Data required} & \textbf{Representation exposed before motion} & \textbf{Screening before motion} & \textbf{Failure attribution} & \textbf{Recovery action} \\
\midrule
\rowcolor{gray!10}
\multicolumn{6}{l}{\textit{(a) Closed-loop policy learning (no exposed instantiation)}} \\
Behavior cloning~\cite{zhao2023learning,chi2023diffusion,chi2024umi}, VLA~\cite{rt2,kim2024openvla,black2024pi0} & demonstrations; pretraining & none; actions generated during execution & \xmark & \xmark & \xmark \\
\midrule
\rowcolor{gray!10}
\multicolumn{6}{l}{\textit{(b) One-shot and few-shot transfer methods that produce an instantiation}} \\
NDF, TAX-Pose~\cite{simeonov2022ndf,pan2022taxpose} & few demos/category & grasp/placement or relative pose & \xmark & \xmark & \xmark \\
Int.\ Warping~\cite{biza2023interaction} & 1 demo + category shape prior & transferred grasp and placement poses & collision-checked planning & \xmark & \xmark \\
DITTO~\cite{heppert2024ditto} & 1 demo & transformed trajectory & grasp and trajectory reachability & \xmark & \xmark \\
Chen et al.~\cite{chen2025tbbf} & 1 demo & frame-level Therblig labels & \xmark & \xmark & \xmark \\
Match Policy~\cite{huang2025matchpolicy} & 1--10 demos & registered key-frame actions & fitness threshold (single camera) & \xmark & \xmark \\
\midrule
\rowcolor{gray!10}
\multicolumn{6}{l}{\textit{(c) Verification, failure screening, and recovery}} \\
MAGIC~\cite{liu2025magic} & 1 demo & contact-analogy trajectory & whole-trajectory simulated rollout & \xmark & next-ranked candidate \\
LLM plan verification~\mbox{\cite{ekpo2024verigraph,park2025safeplan,panov2025verifyllm}} & --- & verified symbolic plan & symbolic plan check & plan-level & plan correction or rejection \\
Runtime failure prediction~\mbox{\cite{romer2025fiper,xu2025faildetect,agia2025sentinel}} & successful rollouts & none & none; detection during execution & \xmark & \xmark \\
SafeGate~\cite{obi2026safegate} & --- & symbolic safety contract & authorize/defer/reject & plan-level & defer to user \\
Hu et al.~\cite{hu2026reliability} & --- & gated pose update & consistency and risk gate & \xmark & reject or scale \\
Schneider et al.~\cite{schneider2026tracing} & labeled failure data & registered object pose & learned failure predictor & learned error-source classifier & source-specific mitigation \\
\midrule
\rowcolor{gray!20}
\textbf{PFO (ours)} & \textbf{1 demo} & \textbf{phase segmentation, frame transform, and object bindings} & \textbf{module slacks and a composite gate} & \textbf{module attribution weights} & \textbf{slack-directed re-binding} \\
\bottomrule
\end{tabularx}\\[2pt]
{\footnotesize \xmark: unavailable at the instantiation interface; ---: not applicable.}
\end{table*}

\vspace{2pt}\noindent\textbf{Closed-loop policy learning.}
ACT~\cite{zhao2023learning}, Diffusion Policy~\cite{chi2023diffusion}, UMI~\cite{chi2024umi}, and vision-language-action (VLA) models such as RT-2~\cite{rt2}, OpenVLA~\cite{kim2024openvla}, and $\pi_0$~\cite{black2024pi0} map observations directly to robot actions in closed loop, so they react to disturbances and to scene variation during execution. Their execution interfaces do not expose contact-phase boundaries, a scene-to-robot transform, or an object binding before motion. PFO applies to pipelines that expose these intermediate estimates. In object-centric transfer, they are the estimates that determine the instantiated trajectory.

\subsection{Screening and Recovery}
Runtime monitors act during execution rather than before motion: FIPER~\cite{romer2025fiper} and FAIL-Detect~\cite{xu2025faildetect} score the rollout as it proceeds, using the policy's action distributions and observations, and Sentinel~\cite{agia2025sentinel} adds a vision-language check on task progress.

MAGIC~\cite{liu2025magic} screens a complete instantiated trajectory before execution. It transfers a manipulation strategy by contact analogy, ranks candidate contact points by a shape-matching score, and keeps the first candidate whose simulated trajectory succeeds. In the reported tasks, the demonstration is treated as a single contact waypoint, and the transform into the robot frame comes from camera calibration.

Other pre-execution screens check a symbolic description of the task or a single pose estimate rather than an instantiated trajectory. VeriGraph~\cite{ekpo2024verigraph} checks actions proposed by a large language model (LLM) against scene-graph constraints and corrects them when one is violated. VerifyLLM~\cite{panov2025verifyllm} translates instructions into linear temporal logic and rewrites steps that are out of order, missing, or redundant. SafePlan~\cite{park2025safeplan} screens prompts and generated code by combining formal logic with chain-of-thought reasoning and rejects what fails. SafeGate~\cite{obi2026safegate} screens natural-language commands with a deterministic decision gate that authorizes, defers, or rejects them; it then verifies the authorized plan against safety contracts before execution. Hu et al.~\cite{hu2026reliability} score the geometric consistency of a vision-guided pose update and the viewing geometry it was estimated from; high-risk updates are rejected or scaled.

Schneider et al.~\cite{schneider2026tracing} detect pose-estimation failures before grasping and use a learned classifier to attribute them to an error source. For poor initialization, they use Bayesian optimization~\cite{biggie2023boicp} to search for a better initial pose and repeat the registration. VeREFINE~\cite{bauer2020verefine} checks candidate poses against the observed scene and uses the resulting verification score to guide further refinement.

In object-centric transfer, changing an estimated object pose changes the trajectory generated from a demonstration; phase segmentation and frame alignment also determine this trajectory. PFO uses the module slacks, not a trained attribution model, to select the estimate to retry. For object binding, PFO evaluates candidate poses with the composite score used to gate execution.

\subsection{Selective Prediction and Calibration}
Selective classification~\cite{geifman2017selective} trades coverage, the fraction of inputs the model acts on, for a lower error rate among them. Conformal prediction~\cite{angelopoulos2023gentle} provides distribution-free guarantees for prediction sets. Conformal risk control~\cite{angelopoulos2024conformal} and Learn Then Test~\cite{angelopoulos2025ltt} use held-out data to control risk. KnowNo~\cite{ren2023knowno} uses conformal calibration to form a set of candidate actions at each step of an LLM plan. The robot requests human input unless the set contains a single action. PFO instead evaluates the estimates of one instantiation, makes an execute-or-reject decision at a fixed zero threshold, and is evaluated on the risk--coverage trade-off; its risk is estimated empirically rather than guaranteed.

\section{System Overview and Problem Formulation}
\label{sec:instantiation_interface}

\subsection{Overview}
\label{sec:overview}
\begin{figure*}[!t]
\centering
\PFOarrowfigure{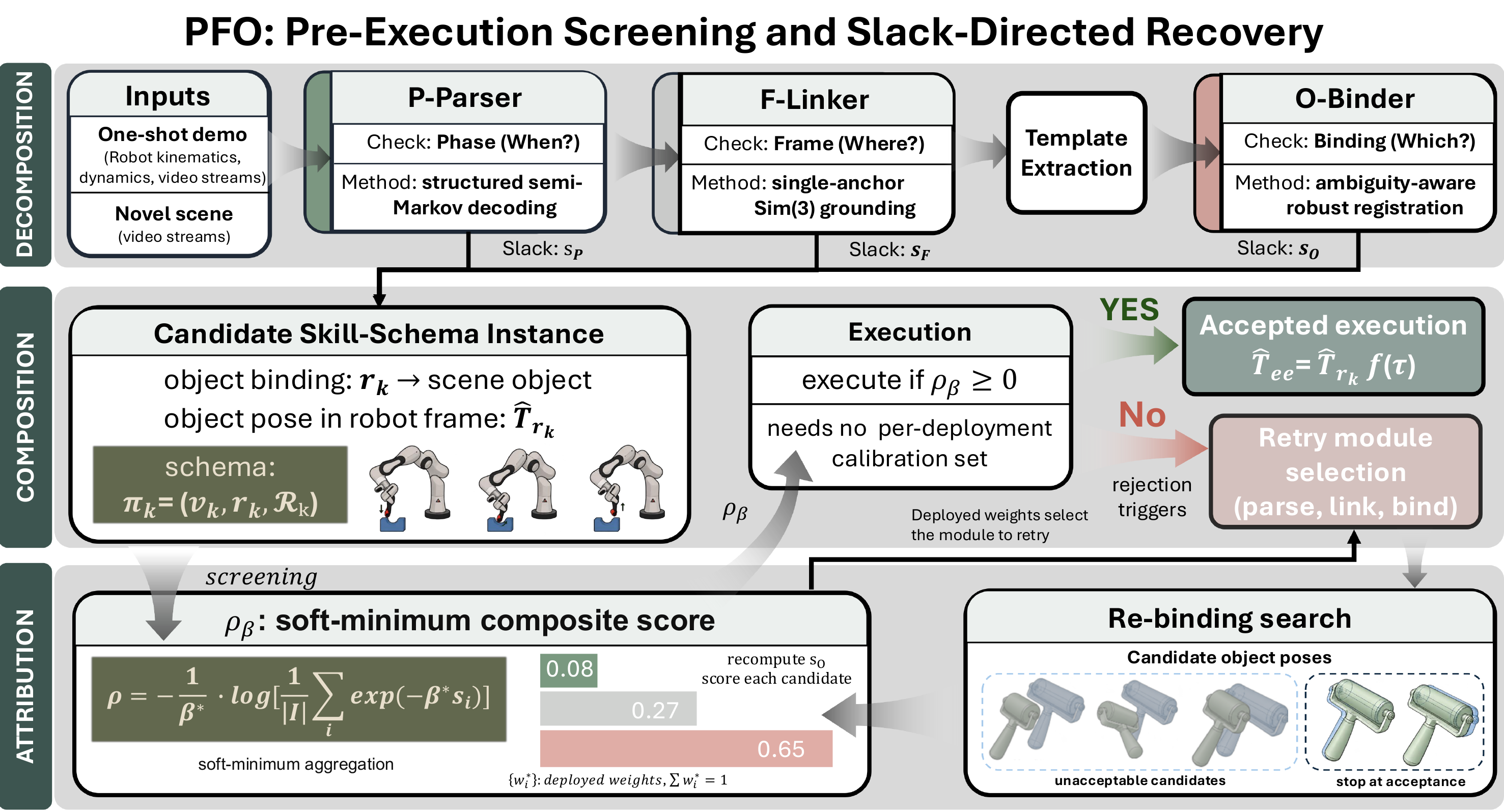}
\caption{\textbf{PFO screening and slack-directed recovery.} PFO computes $s_P$ once per demonstration and $s_F$ and $s_O$ for each test scene. The gate accepts a trajectory when the soft minimum $\rho_\beta$ of the three slacks is nonnegative. After rejection, the deployed weights $w_i^\star$ select the module to retry. If O-Binder is selected, PFO recomputes $\rho_\beta$ for each candidate pose.}
\label{fig:methods_pipeline}
\end{figure*}

PFO operates in two stages: demonstration processing and test-scene screening (Fig.~\ref{fig:methods_pipeline}). The demonstration is parsed by P-Parser and converted into object-centric skill schemas. For each test scene, F-Linker aligns the scene reconstruction to the robot frame, and O-Binder binds each object role to an object pose. Each module returns a slack; $s_P$ is computed once per demonstration, while $s_F$ and $s_O$ are computed per test scene. The composite score $\rho$ is the soft minimum of the three slacks. It gates execution at the deployed threshold $\theta{=}0$ (Sec.~\ref{sec:composition_theory}). After a rejection, PFO uses the module slacks to select the module to retry. For object binding, PFO searches for a new pose and recomputes the composite score to determine whether to execute (Sec.~\ref{sec:retry_hierarchy}). Processing a test scene, from image segmentation through object binding, takes 14.9\,s on average (Sec.~\ref{sec:eval_protocol}).

\subsection{Inputs and Skill-Schema Representation}
\label{sec:system_io}

PFO requires one eye-in-hand demonstration, which provides RGB frames and proprioceptive measurements, including joint torques. We use a neural radiance field (NeRF) to reconstruct the demonstration scene from those frames and each test scene from a capture with the same camera. PFO uses the scene geometry and candidate object point clouds from these reconstructions.

\vspace{2pt}\noindent\textbf{Coordinate frames.}
The end-effector trajectory is expressed in the robot frame, and each monocular reconstruction in its own reconstruction frame. Each reconstruction frame is related to the robot frame by an unknown global similarity transform, an element of Sim(3) with a rotation, a translation, and a scale factor~\cite{byravan2023nerf2real,zhou2023spartn}. F-Linker estimates this transform from a reference view whose image-to-metric scale is fixed (Sec.~\ref{sec:flinker}).

\vspace{2pt}\noindent\textbf{Skill schema.}
We represent a multi-phase task as an ordered sequence of skill schemas $\Pi=(\pi_1,\dots,\pi_K)$. Each schema is a triplet:
\begin{equation*}
\pi_k=(v_k,r_k,\mathcal{R}_k).
\end{equation*}
Here $v_k$ is the executable verb, which is \textit{grasp}, \textit{use}, or \textit{release} in the current implementation; $r_k$ denotes the associated object role; and $\mathcal{R}_k$ is the object-centric motion template. Templates are extracted only for the Therblig segments that involve contact, so each schema describes one object interaction. The schemas keep the order of the demonstration. \emph{Schema} follows the planning usage: the verb and the motion template are fixed, while the object role is a variable bound to a concrete object in each test scene at instantiation. Unlike an action schema, $\pi_k$ has no preconditions or effects. The candidate object point clouds from the demonstration are used for role assignment (Sec.~\ref{sec:lifting_template}); those from each test scene are used for candidate retrieval and registration (Sec.~\ref{sec:obinder}).

\subsection{Object-Centric Replay and Error Sources}
\label{sec:problem_formulation}
We use the object-centric replay model of one-shot imitation~\cite{vitiello2023oneshot}. A demonstrated end-effector trajectory is expressed in the frame of an object and mapped into the test scene by the estimated pose of that object. PFO evaluates the phase segmentation, frame transform, and object binding required to construct this replay.

\vspace{2pt}\noindent\textbf{Conditions for object-centric replay.}
We assume that the task can be represented by $K$ contact phases, each described by one schema, and that the following conditions hold.\par
(a)~For each contact phase $k$, the associated object is described by a single pose $T_{o,k}$ before contact, and this pose remains approximately constant during template extraction and during the pre-contact portion of replay. A soft target may deform after contact; only its pre-contact pose is used to instantiate the trajectory.\par
(b)~For each reconstruction, a single global Sim(3) transform maps its reconstruction frame to the robot frame.\par
(c)~The assignment of each object role in the demonstration is correct and unambiguous.
\par\vspace{3pt}

Let $T_{\text{ee}}(t)\in SE(3)$ be the end-effector pose at time $t$.
We define the object-centric motion $T_{\text{rel}}(t) = T_{o,k}^{-1} T_{\text{ee}}(t)$ on the template-extraction interval $[t_k^{\text{start}},t_k^{\text{end}}]$, over which $T_{o,k}$ is approximately constant (condition~(a)). Let $t_k:[0,1]\rightarrow[t_k^{\text{start}},t_k^{\text{end}}]$ denote the time reparameterization of contact phase $k$. The normalized object-centric motion template is $f_{\mathcal{R}_k}(\tau)=T_{\text{rel}}\bigl(t_k(\tau)\bigr)$.

At deployment, O-Binder selects a robot-frame object pose $\hat{T}_{r_k}$ for each object role, and the instantiated trajectory is
\begin{equation}
\hat{T}_{\text{ee}}^{(k)}(\tau)=\hat{T}_{r_k}\, f_{\mathcal{R}_k}(\tau),\quad \tau\in[0,1].
\label{eq:instantiation}
\end{equation}

Under the replay conditions, an exact frame transform and an exact object binding give $\hat{T}_{r_k}=T_{o,k}^{\mathrm{test}}$. If the phase segmentation is also exact, Eq.~\eqref{eq:instantiation} reduces to
\begin{equation*}
\hat{T}_{\text{ee}}^{(k)}(\tau)=T_{o,k}^{\mathrm{test}}\bigl(T_{o,k}^{\mathrm{demo}}\bigr)^{-1}T_{\text{ee}}(t_k(\tau)).
\end{equation*}
This is the object-centric transfer relation used in one-shot imitation~\cite{vitiello2023oneshot}. Errors in the instantiated trajectory can therefore arise from the phase segmentation, the frame transform, or the object binding.

\vspace{2pt}\noindent\textbf{Error sources.}
PFO screens the three estimates because the trajectory in Eq.~\eqref{eq:instantiation} is fixed before motion and replayed without feedback.
With a phase error, the object-centric template is extracted from the wrong interval of the demonstration and may omit part of the contact motion. With a frame error, otherwise valid object poses are expressed in the wrong robot-frame coordinates, so the robot may approach the object at an incorrect position or orientation. With a binding error, the system selects the wrong object or uses an inaccurate pose estimate for the correct object.

Under the replay conditions, PFO screens for phase, frame, and binding errors before execution. Failures with other causes, including slip, contact dynamics, and hardware variability, are not screened. Sec.~\ref{sec:results_limits} examines the accepted instantiations that failed.

Frame and binding errors can produce similar end-effector deviations after execution, so these deviations do not reliably indicate which module should be retried. PFO instead derives attribution from each module's own evidence (Sec.~\ref{sec:retry_hierarchy}). Sec.~\ref{sec:results_nonredundancy} shows that each module detects failures missed by the other two.

\subsection{Signed Module Slacks and the Soft-Minimum Operator}
\label{sec:rationale_order}

\noindent\textbf{Normalization.}
Before execution, each module computes one or more check values from its own evidence (Sec.~\ref{sec:operators}). To compare values with different units and scales, we convert each check value into a dimensionless sub-slack using its own fixed threshold, such as $5.5$\,mm for F-Linker's tail registration error (Table~\ref{tab:params}):
\begin{equation}
s(x;\tau_x) \;=\;
\begin{cases}
(x-\tau_x)/\tau_x, & \text{if the check requires } x\ge\tau_x,\\
(\tau_x-x)/\tau_x, & \text{if the check requires } x\le\tau_x.
\end{cases}
\label{eq:slack_norm}
\end{equation}
Here, $x$ is the check value and $\tau_x$ is its threshold. Each sub-slack is zero at the threshold, positive on the passing side, and negative on the violating side; its magnitude grows with the distance from the threshold. One check value, P-Parser's boundary-energy margin, is instead converted with a log ratio (Sec.~\ref{sec:pparser}).

\vspace{2pt}\noindent\textbf{Soft-minimum aggregation.}
We use a soft minimum to give greater influence to lower slacks while allowing limited trade-offs near the acceptance boundaries. Within P-Parser and F-Linker, it aggregates the sub-slacks; within O-Binder, it aggregates the per-schema slacks; and across modules, it aggregates the three module slacks. For a finite index set $I$, it is defined as
\begin{equation}
\rho_\beta\bigl(\{s_i\}_{i\in I}\bigr)\;=\;-\tfrac{1}{\beta}\log\frac{1}{|I|}\sum_{i\in I} e^{-\beta s_i}.
\label{eq:selection_score}
\end{equation}
The parameter $\beta>0$ interpolates between the arithmetic mean at small $\beta$ and the hard minimum at large $\beta$. Equation~\eqref{eq:selection_score} is equivalent to the mellowmax operator~\cite{asadi2017mellowmax} with parameter $-\beta$. Related smooth approximations of the maximum and minimum are used to aggregate performance indices in control design~\cite{kreisselmeier1979systematic} and to define a smooth robustness measure for temporal-logic specifications~\cite{pant2017smooth}. We fix $\beta^\star{=}5$ in advance; sensitivity across $\beta$ is reported in Sec.~\ref{sec:results_prediction}.

\vspace{2pt}\noindent\textbf{Pipeline dependence.}
Each slack is computed from its module's own evidence, but the module inputs are generated in pipeline order: P-Parser parses the demonstration once, F-Linker then aligns the scene reconstruction to the robot frame, and O-Binder binds each role in the linked test-scene geometry. An upstream error can therefore invalidate the evidence of a later module and drive its slack negative even when that module itself operates correctly.

\section{Instantiating the Three Checks: P-Parser, F-Linker, and O-Binder}
\label{sec:operators}

Sec.~\ref{sec:instantiation_interface} introduced the module slacks. This section describes how each check computes its slack from its own evidence. The execution gate and slack-directed recovery in Sec.~\ref{sec:gate_retry} use these slacks.

\subsection{P-Parser: Phase Check via Structured Semi-Markov Decoding}
\label{sec:pparser}
\paragraph{Phase-check objective}
P-Parser identifies the contact-related intervals used for object-centric template extraction. It returns a segmentation that satisfies two constraints estimated from labeled demonstrations: the allowed phase transitions and a minimum duration for each phase.

\begin{figure*}[!t]
\centering
\PFOarrowfigure{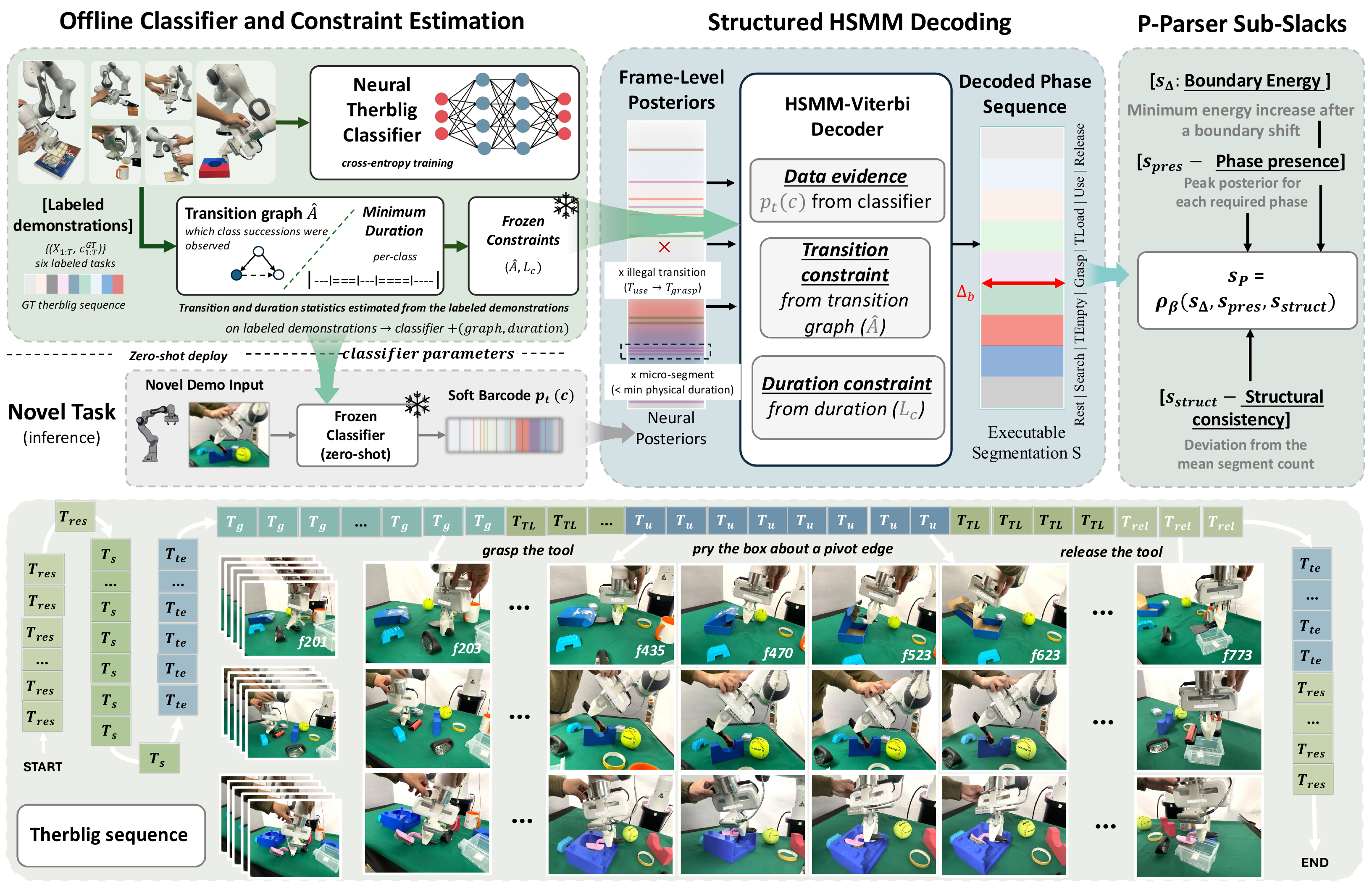}
\caption{\textbf{Zero-shot phase parsing with P-Parser.}
The Therblig classifier~\cite{chen2025tbbf} and constraints learned from labeled demonstrations (left) remain fixed for unseen tasks.
The HSMM decoder combines frame-level posteriors with transition and minimum-duration constraints (center).
The boundary-energy margin, phase presence, and segment count determine $s_P$ (right).
The bottom panel shows an abbreviated Therblig sequence with example frames.}
\label{fig:pparser}
\end{figure*}

\paragraph{Neural evidence and structural constraints}
A Therblig classifier~\cite{chen2025tbbf} produces frame-level class posteriors $p_t(c)$ from proprioceptive features.
The classifier is trained on the labeled demonstrations of the six training tasks in Table~\ref{tab:task_suite}. From the same demonstrations, we construct the binary transition graph $\hat{\mathbf{A}}$, which records the allowed class transitions, and estimate the class-specific minimum durations $L_c$ (Fig.~\ref{fig:pparser}, left).
The hidden semi-Markov model (HSMM) decoder enforces both as hard constraints. During evaluation, the classifier, transition graph, and minimum-duration constraints remain fixed. Every transition in the ground-truth segmentations of the seven unseen tasks occurs in $\hat{\mathbf{A}}$: the unseen tasks introduce new motions but no new phase transitions.

\paragraph{Structured decoding}
Let $\mathcal{S}=\bigl((c_m,b_m,e_m)\bigr)_{m=1}^{M}$ denote an ordered segmentation: segment $m$ has class $c_m$ and spans frames $b_m$ to $e_m$, with duration $d_m=e_m-b_m+1$. The classifier posteriors act as emission probabilities, and the emission energy of $\mathcal{S}$ is
\begin{equation}
\label{eq:pparser_energy}
E(\mathcal{S}) = \sum_{m=1}^{M}\sum_{t=b_m}^{e_m} -\log p_t(c_m).
\end{equation}
The decoder minimizes $E(\mathcal{S})$ subject to $\hat{\mathbf{A}}_{c_{m-1},c_m}=1$ for $m=2,\dots,M$ and $d_m\ge L_{c_m}$ for $m=1,\dots,M$, via Viterbi dynamic programming~\cite{yu2010hsmm}.

\paragraph{P-Parser slacks}
\noindent\textbf{Boundary-energy slack.}
P-Parser also reports the boundary-energy margin. For each decoded boundary $b$, we shift its position by a nonzero $\delta$ of at most $\delta_{\max}$ frames in either direction, holding the adjacent class labels fixed, and evaluate only shifts that preserve segment order and the class-specific minimum durations:
\begin{equation}
\label{eq:boundary_margin}
\begin{aligned}
\Delta E_b(\delta) &=
E(\mathcal{S}_{\text{perturbed}}(\delta)) - E(\mathcal{S}),\\
\Delta_b &=
\min_{\substack{\delta\in[-\delta_{\max},\delta_{\max}]\\ \delta\neq 0}} \Delta E_b(\delta).
\end{aligned}
\end{equation}
For each decoded segment~$m$, $\Delta_m$ is the smallest $\Delta_b$ over its boundaries, divided by its mean per-frame emission energy. The demonstration-level boundary margin is $\Delta=\min_m \Delta_m$. A small value indicates weak support for the position of at least one decoded boundary. We use a log ratio because $\Delta$ spans several orders of magnitude:
\begin{equation}
s_\Delta = \log\!\bigl(\Delta\,/\,\tau_\Delta\bigr),
\label{eq:boundary_slack}
\end{equation}
so that $s_\Delta=0$ at the threshold $\tau_\Delta$.

\vspace{2pt}\noindent\textbf{Phase-presence slack.}
A large boundary margin does not ensure that all required contact phases are present. For example, a demonstration dominated by non-contact motion may have locally well-supported boundaries but omit a contact phase. For each required contact phase $\phi$ (\opname{grasp}, \opname{use}, or \opname{release}), P-Parser uses the maximum frame-level posterior $\max_t p_t(\phi)$ as the phase-presence score. Equation~\eqref{eq:slack_norm} converts this score into $s_{\mathrm{pres},\phi}$ with threshold $\tau_{\mathrm{pres}}$, and Eq.~\eqref{eq:selection_score} combines the three phase-specific slacks into $s_{\mathrm{pres}} = \rho_\beta\bigl(\{s_{\mathrm{pres},\phi}\}\bigr)$.

\vspace{2pt}\noindent\textbf{Segment-count slack.}
An incorrect parse can produce far too many segments or far too few, so the count itself is checked. The decoded count $M$ includes segments of all classes and is distinct from $K$, which counts only the contact-related schemas retained for templates. Let $z = |M-\bar n|/\sigma_n$ measure the deviation of $M$ from the fixed reference statistics $(\bar n,\sigma_n)$, the mean and standard deviation of segment counts across the labeled demonstrations. Equation~\eqref{eq:slack_norm} converts $z$ into $s_{\mathrm{struct}}$, which is nonnegative exactly when $M$ lies within $\tau_z$ standard deviations of $\bar n$.
The P-Parser module slack is
\begin{equation}
s_P = \rho_\beta\!\bigl(s_\Delta,\; s_{\mathrm{pres}},\; s_{\mathrm{struct}}\bigr).
\label{eq:pparser_module_slack}
\end{equation}

\subsection{F-Linker: Frame Alignment Check via Single-Anchor Sim(3)}
\label{sec:flinker}
\paragraph{Frame-check objective}
Object poses read from the monocular NeRF reconstruction~\cite{mildenhall2020nerf} are expressed in the reconstruction frame, not the robot frame; using them directly would produce systematic contact errors. F-Linker estimates the Sim(3) transform to the robot frame from one reference-view anchor and derives its module slack from the registration residuals.

\paragraph{Similarity alignment from a reference view}
For both the demonstration and the test scene, a reference image is captured from the same fixed camera pose. The foreground mask of the reference view is expressed in metric coordinates with a fixed image-to-metric scale. We first rotate the reconstruction using a plane fitted to its geometry, then take the top-down projection. We estimate scale by comparing the sizes of the projection and the mask. Registration aligns the projection with the mask by translation and rotation in the table plane. A fixed transform from the metric frame of the table to the robot base completes the mapping. The resulting transform $\hat{G}=(c,R,t)\in\mathrm{Sim}(3)$ maps the reconstruction frame to the robot frame, with a scale $c$, a rotation $R$, and a translation $t$.

\paragraph{Integrated source-to-target precision}
We summarize alignment by averaging the source-to-target precision over distance tolerances up to $\tau_{\max}$, which is equivalent to a truncated residual score:
\begin{equation}
\bar{F}_{\mathrm{prec}} = \frac{1}{N_{\mathrm{src}}} \sum_{i=1}^{N_{\mathrm{src}}} \Bigl(1 - \frac{\|r_i^{\mathrm{src\to tgt}}\|}{\tau_{\max}}\Bigr)_{\!+},
\label{eq:auc_precision}
\end{equation}
where $r_i^{\mathrm{src\to tgt}}$ is the residual from source point $i$ to its nearest target point, $N_{\mathrm{src}}$ is the number of source points, and $(\cdot)_+$ is the positive part. The source is the top-down projection of the reconstructed scene and the target is the reference-view foreground mask.

\paragraph{Tail registration error}
Residuals above $\tau_{\max}$ all contribute zero to $\bar{F}_{\mathrm{prec}}$. We therefore use the 95th percentile of the bidirectional Chamfer residuals, $\epsilon_{q95}$, as a tail measure.

\paragraph{F-Linker slack}
Equation~\eqref{eq:slack_norm} converts $\bar{F}_{\mathrm{prec}}$ into $s_{\mathrm{prec}}$ with threshold $\tau_{\mathrm{prec}}$, and $\epsilon_{q95}$ into $s_{\mathrm{tail}}$ with threshold $\tau_{q95}$. The module slack is
\begin{equation}
s_F \;=\; \rho_\beta(s_{\mathrm{prec}},\, s_{\mathrm{tail}}).
\label{eq:flinker_module_slack}
\end{equation}

\subsection{Demonstration Processing: Role Assignment and Template Extraction}
\label{sec:lifting_template}
\paragraph{Converting Therblig segments into schemas}
P-Parser outputs the decoded Therblig segmentation $\mathcal{S}$ for the demonstration. We retain \opname{grasp}, \opname{use}, and \opname{release}; the final approach and the gripper closure are treated as one \opname{grasp} segment. The retained segments are re-indexed by $k$, and the verb $v_k$ of schema $\pi_k$ is the executable verb of its source Therblig class.

\paragraph{Role assignment in the demonstration}
After the F-Linker transform, each candidate object is expressed in the robot frame. Each object role is assigned to the candidate object that the end-effector interacts with during the corresponding contact phase, and the three roles are assigned to different candidate objects. This assignment has no check of its own (Sec.~\ref{sec:limitations}).

\paragraph{Template extraction in the object frame}
The template $f_{\mathcal{R}_k}$ of Eq.~\eqref{eq:instantiation} is extracted as in Sec.~\ref{sec:problem_formulation}, with the pose of the object assigned to role $r_k$ in place of $T_{o,k}$. At deployment, O-Binder selects and checks a test-scene pose for role $r_k$ (Sec.~\ref{sec:obinder}).

\subsection{O-Binder: Object Binding Check via Registration and Kinematic Feasibility}
\label{sec:obinder}

\paragraph{Object-binding objective}
O-Binder receives each role's object point cloud from the demonstration and the test-scene geometry transformed by F-Linker into the robot frame. It generates and ranks candidate object poses in $SE(3)$.
Clutter and object symmetries can produce several geometrically plausible candidates. O-Binder therefore returns a binding margin based on geometric fit, candidate separation, and kinematic feasibility. The check is geometric and does not verify the intended semantic identity of the object (Secs.~\ref{sec:results_limits} and~\ref{sec:limitations}).

\paragraph{Candidate generation and retrieval}
Candidate clusters $\{C_i\}$ are formed from the aligned test-scene points by density-based clustering (DBSCAN)~\cite{ester1996dbscan}. The clusters are ranked by coarse size and color consistency with $P^{D}_{r_k}$, the object point cloud of role $r_k$ from the demonstration; the top $K_{\mathrm{r}}$ clusters are retained for pose estimation.

\paragraph{Pose estimation}
For each retained cluster $C_i$, fast point feature histograms (FPFH)~\cite{rusu2009fpfh} and RANSAC~\cite{fischler1981ransac} provide an initial rigid transform from $P^{D}_{r_k}$ to $C_i$. Iterative closest point (ICP)~\cite{besl1992icp} refines this transform, producing $T_i\in SE(3)$ together with registration fitness $\text{fit}_i$ and inlier root-mean-square error (RMSE) $\text{rmse}_i$. The corresponding object pose in the robot frame is $T_i T_{o,k}^{\mathrm{demo}}$.

\paragraph{Kinematic feasibility}
A candidate with a good geometric match may still be infeasible for the robot. Each candidate is checked against workspace, tilt, and table-clearance constraints. Let $s_{\text{kin}}(T)$ be the minimum normalized slack over these constraints.

\paragraph{Candidate ranking}
Candidates are ranked by registration fitness, registration error, and multiplicative penalty factors:
\begin{equation}
\varphi(T_i)=\text{fit}_i\cdot \exp\!\left(-\frac{\text{rmse}_i}{v_{\mathrm{vox}}}\right) \cdot \kappa_i.
\label{eq:ranking_value}
\end{equation}
The normalization $v_{\mathrm{vox}}$ is the registration voxel size, and $\kappa_i$ collects the penalties for kinematic infeasibility, implausible size, and surface misalignment; each is positive, at most one, and equal to one when no penalty applies.

\paragraph{Binding margin}
Let $T^\star$ be the best candidate under $\varphi$, and let $\Gamma(T) \coloneqq \varphi(T)-\max_{T'\text{ on another cluster}}\varphi(T')$ be the score separation of candidate $T$. O-Binder uses four dimensionless sub-slacks: Equation~\eqref{eq:slack_norm} converts the registration fitness, a bidirectional RMSE, and the separation $\Gamma(T)$ into $s_{\text{fit}}(T)$, $s_{\text{rmse}}(T)$, and $s_{\text{gap}}(T)$ using thresholds $\tau_{\text{fit}}$, $\tau_{\text{rmse}}$, and $\tau_{\text{gap}}$; the fourth is the kinematic slack $s_{\text{kin}}(T)$ defined above. Each sub-slack is nonnegative when its corresponding check passes. The binding margin of a candidate is
\begin{equation}
\label{eq:obinder_margin}
m(T)=\min\big(s_{\text{fit}}(T),\; s_{\text{rmse}}(T),\; s_{\text{gap}}(T),\; s_{\text{kin}}(T)\big),
\end{equation}
and the selected margin for schema $k$ is $m_k \coloneqq m(T^\star)$. The hard minimum keeps the smallest sub-slack. Since the four sub-slacks are already normalized by their own thresholds, we use $s_{O,k}=m_k$.
\paragraph{O-Binder slack}
The per-schema slacks combine into the O-Binder module slack
\begin{equation}
s_O \;=\; \rho_\beta\!\bigl(\{s_{O,k}\}_{k=1}^{K}\bigr).
\label{eq:obinder_module_slack}
\end{equation}

\begin{figure*}[!t]
\centering
\PFOarrowfigure{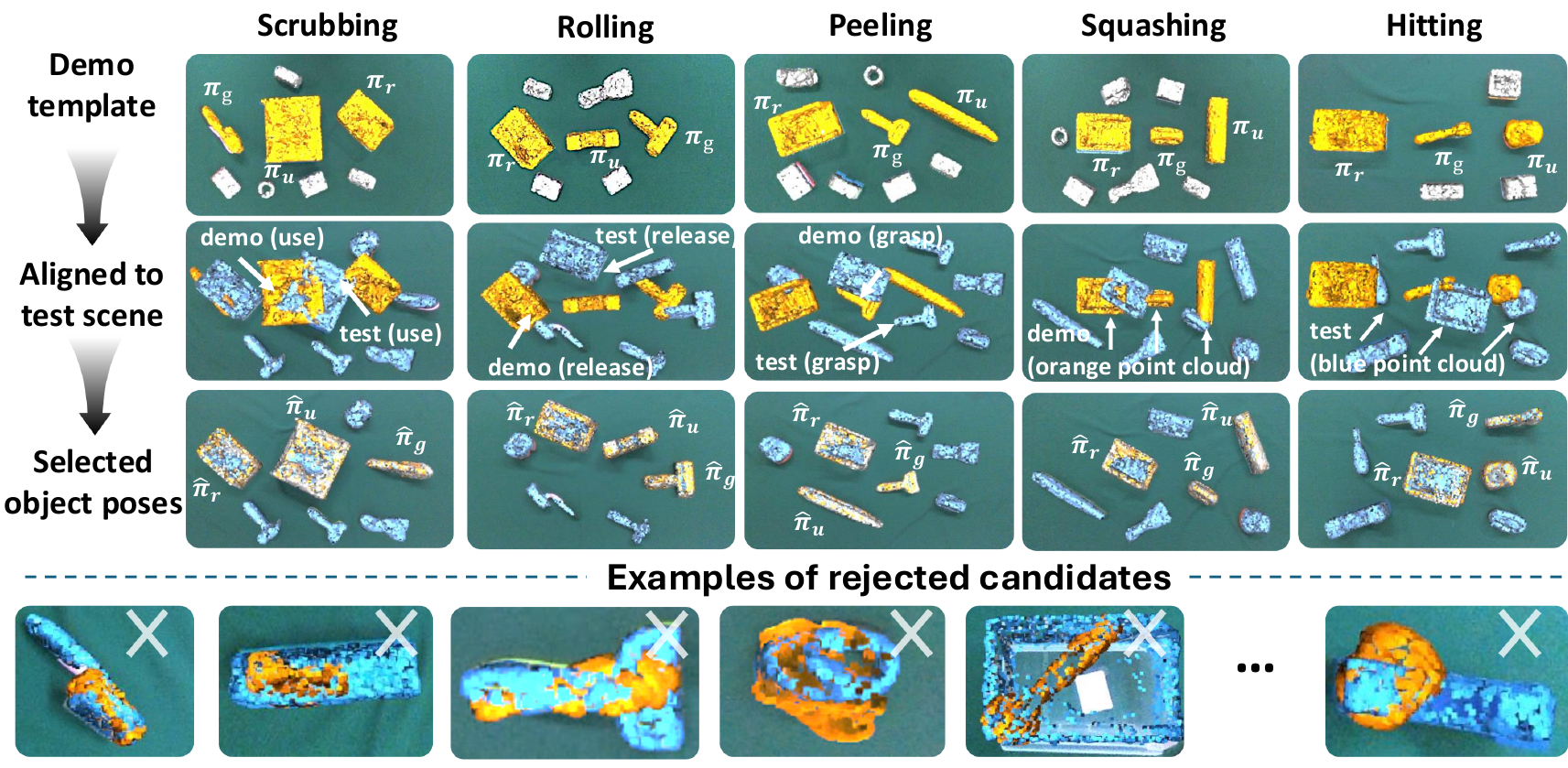}
\caption{\textbf{Skill-schema instantiation on five test tasks.} The top row shows the demonstration objects for the grasp, use, and release schemas ($\pi_g, \pi_u, \pi_r$). The second row overlays demonstration (orange) and test-scene (blue) point clouds. The third shows the poses selected by O-Binder. Hats denote instantiated schemas and crosses mark rejected candidates.}
\label{fig:schema_instantiation}
\end{figure*}

\noindent Fig.~\ref{fig:schema_instantiation} shows qualitative instantiations of the parse--link--bind pipeline on five of the seven tasks.

\section{The Composite Gate and Slack-Directed Recovery}
\label{sec:gate_retry}

\subsection{Composite Score and Execution Gate}
\label{sec:composition_theory}

For an instantiation $\mathcal{X}$, the three checks in Sec.~\ref{sec:operators} yield the module slacks $\mathbf{s}=(s_P,s_F,s_O)$. Their soft minimum gives the composite score $\rho_\beta(\mathcal{X})=\rho_\beta(\mathbf{s})$ (Eq.~\eqref{eq:selection_score}). We write $\rho$ for the score at $\beta^\star$.

\vspace{2pt}\noindent\textbf{Aggregation requirements.}
The three estimates jointly determine the instantiated trajectory. A manipulation task can tolerate some deviation in the motion relative to the object. A small error in one estimate may still allow task completion when the other estimates are accurate. We use the module slacks as evidence for the execution decision and allow a slightly negative slack to be traded off against the remaining slacks. This trade-off is limited: a sufficiently low module slack still causes rejection. The hard minimum allows no such trade-off. The arithmetic mean is smooth, but a high slack in one module can compensate for a low slack in another. We therefore use a smooth approximation of the minimum. Sec.~\ref{sec:results_prediction} shows that the hard minimum rejects about half of the successful rollouts at the zero threshold, and Sec.~\ref{sec:results_limits} shows the cost: most accepted failures pass the gate because of this trade-off.

\vspace{2pt}\noindent\textbf{Execution threshold.}
PFO executes an instantiation when $\rho_\beta(\mathcal{X})\ge\theta$. The composite score is zero when all checks are at their acceptance boundaries. We use this value as the deployed threshold; no calibration data are needed to set this threshold. For comparison, a calibrated threshold can be estimated as
\begin{equation*}
\theta(\alpha)\;=\;\mathrm{Quantile}_{\alpha}\!\left(\{\rho_\beta(\mathcal{X}_j) : y_j=\mathrm{success},\; j=1,\dots,n\}\right)
\end{equation*}
from successful calibration rollouts. The parameter $\alpha$ is the nominal fraction of successful calibration rollouts (recorded outcome $y_j=\mathrm{success}$) allowed to fall below the threshold.

\begin{figure*}[!t]
\centering
\PFOarrowfigure{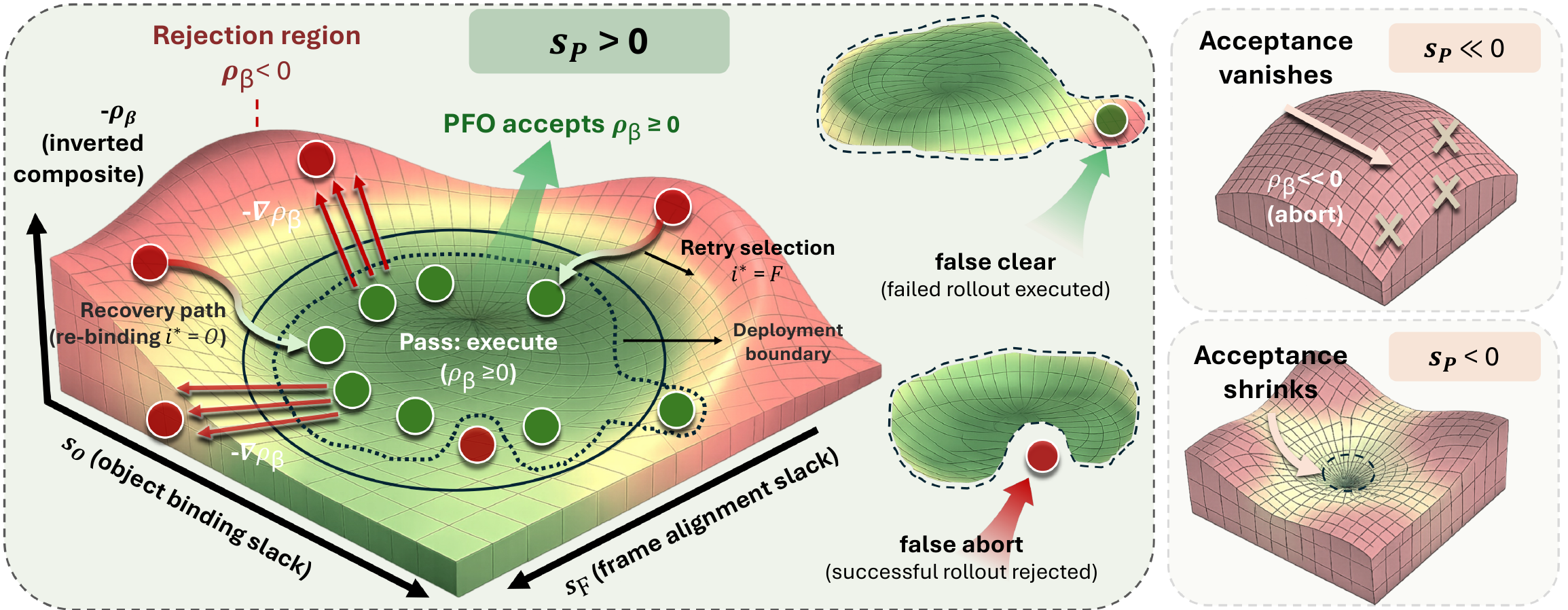}
\caption{\textbf{Joint effect of phase, frame, and object slacks on the execution decision.}
The horizontal axes show $s_F$ and $s_O$. The height of each schematic surface represents $-\rho_\beta(s_P,s_F,s_O)$. As phase slack $s_P$ decreases, the accepted region shrinks and eventually disappears.
The insets illustrate a false clear (green dot) and a false abort (red dot).}
\label{fig:decision_regions}
\end{figure*}

\subsection{Module Selection and Re-binding}
\label{sec:retry_hierarchy}

To select the module to retry, we differentiate the composite score with respect to each module slack:
\begin{equation}
w_i \;=\; \frac{e^{-\beta s_i}}{\sum_j e^{-\beta s_j}} \;=\; \frac{\partial \rho_\beta}{\partial s_i}.
\label{eq:bottleneck_weights}
\end{equation}
The weights are positive and sum to one. The smallest slack receives the largest weight, and the composite score is nondecreasing in every $s_i$. The weights in Eq.~\eqref{eq:bottleneck_weights} rank modules by the sensitivity of the composite score to their slacks. Algorithm~\ref{alg:PFO_main} applies clipping and masking to obtain the deployed weights used for retry selection. After rejection, PFO selects the module with the largest deployed weight among modules with valid measured slacks, equivalently the module whose clipped slack is smallest among them. Ties are broken in pipeline order (P, F, O). The algorithm starts re-binding when O-Binder is selected and otherwise returns a rejection decision and the selected module.

Algorithm~\ref{alg:PFO_main} modifies the exact sensitivity weights in two ways. First, each measured slack is clipped to $[-0.5, 0.5]$ before the softmax (Table~\ref{tab:params}). This limits the influence of a very negative downstream slack after an upstream violation. Second, modules without valid measured slacks are excluded from the softmax (masking). When O-Binder produces no binding at all, its slack is fixed at the missing-target value $-1$ (Table~\ref{tab:params}) rather than measured. In this case, O-Binder is excluded from retry selection, so an upstream module is selected and re-binding is not attempted. When no slack is clipped and no module is excluded, the deployed weights equal the exact sensitivity weights in Eq.~\eqref{eq:bottleneck_weights} evaluated at $\beta^\star$. Sec.~\ref{sec:results_attribution} compares the deployed selection with the annotated failure stage and with the selection made from the raw slacks.

\vspace{2pt}\noindent\textbf{Slack-directed re-binding.}
Re-binding selects the role with the smallest margin among the existing bindings and searches for a new object pose. Each candidate pose is used to map the same motion template into the test scene, producing a trajectory. The phase segmentation, frame transform, and scene reconstruction remain unchanged. We generate pose candidates for that role by registering each retained cluster from a fixed set of initial poses. If no candidate passes the gate, we repeat registration with new random seeds (Table~\ref{tab:params}). Each candidate is scored by its recomputed composite score $\rho$ rather than by the ranking value $\varphi$. The search stops at the first candidate that passes the gate and otherwise retains the candidate with the largest score.

\begin{algorithm}[t]
\caption{PFO screening and slack-directed recovery.}
\label{alg:PFO_main}
\begin{algorithmic}[1]
\REQUIRE demonstration $\mathcal{D}$; scene reconstructions $\mathrm{recon}_{\mathrm{demo}}$ and $\mathrm{recon}$; reference images $V_{\mathrm{ref}}^{\mathrm{demo}}$ and $V_{\mathrm{ref}}^{\mathrm{test}}$; fixed parameters (Table~\ref{tab:params})
\ENSURE final execution decision; on rejection, the selected retry module
\item[] \textbf{Process the demonstration once}
\STATE $\mathcal{S}, s_P \leftarrow \opname{P-Parser}(\mathcal{D})$
\STATE $\hat G_{\mathrm{demo}} \leftarrow \opname{F-Linker}(\mathrm{recon}_{\mathrm{demo}}, V_{\mathrm{ref}}^{\mathrm{demo}})$
\STATE $\Pi, \{P^{D}_{r}\} \leftarrow \opname{Process-Demo}(\mathcal{D}, \mathcal{S}, \mathrm{recon}_{\mathrm{demo}}, \hat G_{\mathrm{demo}})$ \COMMENT{Sec.~\ref{sec:lifting_template}}
\item[] \textbf{Screen the test scene}
\STATE $\hat{G}, s_F \leftarrow \opname{F-Linker}(\mathrm{recon}, V_{\mathrm{ref}}^{\mathrm{test}})$
\FOR{each schema $\pi_k \in \Pi$}
  \STATE $\hat T_{r_k}, m_k \leftarrow \opname{O-Binder}(P^{D}_{r_k}, \mathrm{recon}, \hat{G}, f_{\mathcal{R}_k})$
  \STATE $s_{O,k} \leftarrow m_k$ \textbf{if} $\hat T_{r_k} \neq \emptyset$, \textbf{else} $-1$
\ENDFOR
\STATE $s_O \leftarrow \rho_{\beta^\star}(\{s_{O,k}\}_k)$, marked as unmeasured if no role has a binding
\STATE $\rho \leftarrow \rho_{\beta^\star}(s_P, s_F, s_O)$ \COMMENT{Eq.~\eqref{eq:selection_score}}
\IF{$\rho \geq \theta$}
  \RETURN \textbf{execute} with $\{\hat T_{r_k} f_{\mathcal{R}_k}(\tau)\}_k$
\ENDIF
\item[] \textbf{Recover after rejection}
\STATE $A \leftarrow$ modules with valid measured slacks
\STATE $\tilde s_i \leftarrow \mathrm{clip}(s_i, -0.5, 0.5)$ \textbf{for each} $i \in A$
\STATE $w_i^\star \leftarrow \mathrm{softmax}_{i\in A}(-\beta^\star \tilde{s}_i)$
\STATE $i^\star \leftarrow \arg\max_{i\in A} w_i^\star$
\IF{$i^\star$ is O-Binder}
  \STATE select the role with the smallest $m_k$ among roles with an existing binding
  \FOR{each re-binding candidate}
    \STATE update the binding; recompute $s_O$ and $\rho$
    \IF{$\rho\ge\theta$}
      \RETURN \textbf{execute} with $\{\hat T_{r_k} f_{\mathcal{R}_k}(\tau)\}_k$
    \ENDIF
  \ENDFOR
  \STATE retain the binding with the largest $\rho$ among the original and new candidates
\ENDIF
\RETURN \textbf{reject} and $i^\star$
\end{algorithmic}
\end{algorithm}

\subsection{Properties and Scaling Dependence}

\noindent\textbf{Approximation bound.}
By the log-sum-exp bound~\cite[Sec.~3.1.5]{boyd2004convex},
\begin{equation}
s_{\min}\;\le\;\rho_\beta(\mathbf{s})\;\le\;s_{\min}+\tfrac{1}{\beta}\log 3,
\qquad s_{\min}\coloneqq\min_i s_i.
\label{eq:sandwich}
\end{equation}
Therefore, $\rho_\beta<\theta$ whenever $s_{\min}<\theta-\tfrac{1}{\beta}\log 3$. A sufficiently low module slack cannot be compensated by the other two: an object binding whose slack is well below zero is rejected even when the phase segmentation and the frame alignment are accurate. Fig.~\ref{fig:decision_regions} illustrates how the three module slacks jointly determine the execution decision.

A finite $\beta$ smooths the hard minimum near the decision boundary, so the gate can accept an instantiation with a slightly negative module slack.

\vspace{2pt}\noindent\textbf{Dependence on slack scaling.}
Any strictly increasing transformation of the composite score, with the threshold transformed accordingly, leaves the execution decision unchanged. Rescaling only one module slack is different: even if its zero boundary remains unchanged, the rescaling alters both the composite score and the relative sensitivity weights. The gate therefore uses the normalized module slacks defined in Sec.~\ref{sec:rationale_order}. Clipping is applied only after rejection, when Algorithm~\ref{alg:PFO_main} computes the deployed weights; the gate itself uses the unclipped slacks.

\section{Experimental Setup}
\label{sec:exp_setup}

\subsection{Diagnostic Localization}
\label{sec:failure_taxonomy}
The gate determines whether to execute, and the deployed weights select the module to retry. In the evaluation, we analyze rejections and failed executions by looking for the first module in pipeline order with a negative measured slack. We use this order because an upstream violation can invalidate downstream evidence. This first-violation rule identifies the earliest violated check, not the physical root cause.

\subsection{Evaluation Protocol}
\label{sec:eval_protocol}
We evaluate one-shot spatial transfer in randomized test scenes. All evaluation rollouts are real-world, executed on a Franka Emika Panda equipped with a wrist-mounted Intel RealSense D435 camera.
Simple scenes contain only task-related objects. Cluttered scenes contain 3--10 more objects. Target-unavailable scenes contain no usable target.

\paragraph{Rollout pools}
The \emph{primary pool} consists of 451 target-present rollouts, transferred from five or six demonstrations per task. The \emph{extended pool} ($N{=}555$) adds 104 phase-negative controls: target-present rollouts, each transferred from a demonstration that fails the phase-presence check. Together with the 170 target-unavailable rollouts, the extended pool forms the 725 base rollouts. For phase-negative-control and target-unavailable rollouts the correct decision is to reject. Each rollout uses one demonstration.

\paragraph{Audit of recorded gate decisions}
Every base rollout is run once on the robot, regardless of the initial gate decision recorded before motion, and that decision is compared with the outcome of the same rollout. A successful rollout recorded as reject is a \emph{false abort}; a failed rollout recorded as execute is a \emph{false clear}. The false-clear rate among recorded execute decisions therefore equals the conditional risk $P(\text{fail}\mid\text{execute})$; the false-abort rate is the fraction of successful rollouts recorded as reject.
We ran 725 base rollouts on the robot and executed 47 additional trajectories after re-binding (Sec.~\ref{sec:results_recovery}), for a total of 772 runs.

\paragraph{Outcome and failure-stage annotations}
We label each recorded rollout as successful or failed for calibration, baseline training, and evaluation. Each failure is assigned to a stage---\emph{segmentation}, \emph{alignment}, \emph{grasp}, \emph{use}, or \emph{release}. These stage labels are used to evaluate the first-violation rule, the deployed weights, and the raw-slack argmin.

\paragraph{Data splits}
We use the same five calibration/test splits of the extended pool for all methods, with rollouts sampled within each task. Each split contains 52 calibration rollouts and 503 test rollouts. Primary-pool analyses, including recovery, use the primary-pool rollouts in each test subset. For diagnostic evaluation, we add the same 170 target-unavailable rollouts to every test subset.

\paragraph{Reported metrics}
We report coverage (the fraction of rollouts accepted by the gate), conditional risk, false-abort rate, and execution precision (the success rate among accepted rollouts). To summarize performance across thresholds, we use the area under the receiver operating characteristic curve (AUROC) and the area under the generalized risk--coverage curve (AUGRC)~\cite{traub2024augrc}. Fig.~\ref{fig:composite_risk_coverage} shows how conditional risk varies with coverage as the threshold changes~\cite{geifman2017selective}. In Tables~\ref{tab:baseline_published} and~\ref{tab:baseline_ablation}, \mbox{Cov@R${\le}$5\%} is the highest coverage observed at a conditional risk of 5\% or less. We compute these metrics in each test subset and report their means over the five splits.

\paragraph{Calibrated threshold for comparison}
PFO fixes its execution threshold at zero, avoiding an additional calibration step before deployment. For each baseline, we set the calibrated cutoff $\theta(\alpha)$ to the $\alpha$-quantile of its scores on successful calibration rollouts. The baseline thresholds are applied unchanged to the test subset (Tables~\ref{tab:symmetric_gate} and~\ref{tab:baseline_published}).

\paragraph{Confidence intervals}
Rollouts from the same demonstration share the P-Parser result. We obtain a 95\% bootstrap interval for PFO's mean conditional risk on the primary pool by resampling demonstrations together with their rollouts 2{,}000 times. Each resample is applied to all five test subsets (Sec.~\ref{sec:results_prediction}).

\paragraph{Latency}
P-Parser processes each demonstration once, taking 30.5\,ms on average after warm-up. Processing a test scene takes 14.9\,s, including 3.4\,s for F-Linker and O-Binder. Perception preprocessing includes image segmentation and instant-NGP~\cite{mueller2022instant} reconstruction on an RTX 4090. Once the module slacks are available, computing the composite score, gate decision, and deployed weights takes less than 10\,ms on average.

\paragraph{Fixed parameters}
The module thresholds were selected empirically. We evaluate PFO using the same thresholds and $\beta^\star$ across all seven test tasks (Table~\ref{tab:params}).

\paragraph{Reproducibility details}
Scene layouts are recorded, and repeated executions, including re-binding, use the same object placements.
\begin{table}[t]
\caption{Fixed parameter values used throughout the evaluation.}
\label{tab:params}
\centering
\renewcommand{\arraystretch}{1.15}
\footnotesize
\begin{tabularx}{\columnwidth}{@{}lY@{}}
\toprule
\textbf{Module} & \textbf{Values} \\
\midrule
P-Parser & $\tau_\Delta{=}0.001$ (normalized energy rise); perturbation window $\delta_{\max}{=}10$ frames; $\tau_{\mathrm{pres}}{=}0.5$ (peak posterior); $\tau_z{=}3$ with reference $(\bar n,\sigma_n){=}(17,1.5)$ \\
F-Linker & $\tau_{\mathrm{prec}}{=}0.90$; $\tau_{q95}{=}5.5$\,mm; tolerance bound $\tau_{\max}{=}10$\,mm \\
O-Binder & $\tau_{\mathrm{fit}}{=}0.70$; $\tau_{\mathrm{rmse}}{=}10$\,mm (bidirectional); $\tau_{\mathrm{gap}}{=}0.02$; kinematic bounds: tilt ${\le}45^\circ$, yaw unconstrained, workspace spanning the table extent, with its floor at the table plane and a $0.4$\,m ceiling; retrieval keeps the top $K_{\mathrm{r}}{=}6$ clusters \\
Composite & $\beta^\star{=}5$; slack clip $[-0.5,0.5]$; missing-target value $s_{O,k}{=}{-}1$; deployed threshold $\theta{=}0$ \\
Re-binding & initial poses: 8 evenly spaced yaw angles and 4 principal-axis alignments, followed by up to 10 random restarts \\
\bottomrule
\end{tabularx}
\end{table}

\subsection{Task Suite and Baselines}
\label{sec:task_suite}
Table~\ref{tab:task_suite} lists the manipulation tasks; the test set comprises the seven unseen tasks. Each task uses 20 layouts: 10 simple, five cluttered, and five target-unavailable layouts. In the primary pool, four to six demonstrations are transferred to each target-present layout.

\paragraph{Baseline rejection methods}
Table~\ref{tab:baseline_published} compares supervised classifiers, one-class and out-of-distribution (OOD) detectors, and calibrated conjunction gates. The two classifiers labeled \emph{on raw evidence} use a 51-dimensional evidence vector from the transfer pipeline. The other methods use the three module slacks. Table~\ref{tab:baseline_ablation} compares decision-rule variants and P-Parser decoders. \emph{No screening} executes every rollout. End-to-end policies are discussed in Related Work but are not used as rejection baselines. They generate robot actions, whereas the baselines decide whether to execute a transferred trajectory.

\paragraph{Baseline configurations}
Both conjunction gates set a threshold for each module using its slacks on successful calibration rollouts. Quantile AND uses the empirical $\alpha$-quantile. Bonferroni AND divides $\alpha$ equally among the three modules and uses the $(\alpha/3)$-quantile. Both gates subtract each threshold from the corresponding slack and take the smallest difference as the score. A nonnegative score means that all three modules pass (Table~\ref{tab:symmetric_gate}).
The supervised classifiers are refitted on every calibration subset. LR (logistic regression) uses $C{=}1$, with median imputation and z-scoring for the 51-dimensional evidence vector. GBDT (gradient-boosted decision trees) uses depth 3 and 200 boosting rounds.

\begin{table}[t]
\caption{Tasks used for classifier training and unseen-task evaluation. $K$ is the number of retained contact-related schemas.}
\label{tab:task_suite}
\centering
\footnotesize
\setlength{\tabcolsep}{3pt}
\begin{tabularx}{\columnwidth}{@{}lcX@{}}
\toprule
\textbf{Task} & $K$ & \textbf{Representative \opname{use}-phase motion template ($\mathcal{R}_k$)} \\
\midrule
\multicolumn{3}{@{}l}{\textit{Labeled tasks used for classifier training}} \\
pick-place & 2 & vertical translation along gravity axis \\
cutting    & 3 & periodic sweep along a blade axis \\
gluing     & 3 & continuous path tangent to the seam \\
pouring    & 3 & single-axis wrist rotation \\
brushing   & 3 & alternating surface-parallel sweeps \\
wiping     & 3 & cycloidal in-plane surface sweep \\
\midrule
\multicolumn{3}{@{}l}{\textit{Unseen tasks for zero-shot phase parsing and one-shot spatial transfer}} \\
prying    & 3 & arc rotation about a pivot edge \\
hitting   & 3 & rapid linear approach to a point \\
peeling   & 3 & tangential stroke along the peeling edge \\
poking    & 3 & axial approach to a target site \\
rolling   & 3 & arc trajectory along a contact ridge \\
scrubbing & 3 & cycloidal path constrained to the surface \\
squashing & 3 & slow axial approach to a soft target \\
\bottomrule
\end{tabularx}
\end{table}

\begin{table}[t]
\caption{\textbf{Gate comparison under a single protocol} (extended pool, $N{=}555$). Each method's first row is its own decision rule; \textnormal{\emph{+ calibrated threshold}} moves the rule's cutoff to $\theta(\alpha)$.}
\label{tab:symmetric_gate}
\centering
\renewcommand{\arraystretch}{1.15}
\setlength{\tabcolsep}{5pt}
\begin{tabular}{lcccc}
\toprule
\textbf{Method} & \textbf{Cal.} & \textbf{Coverage}$\uparrow$ & \textbf{Risk$|$ex} & \textbf{FA}$\downarrow$ \\
\midrule
\rowcolor{gray!15}Ours ($\rho_\beta\ge0$) & none & \textbf{59.0\%{\scriptsize$\pm$0.3}} & 4.5\%{\scriptsize$\pm$0.2} & \textbf{2.5\%{\scriptsize$\pm$0.2}} \\
Quantile AND & \checkmark & 45.2\%{\scriptsize$\pm$2.2} & 3.5\%{\scriptsize$\pm$1.1} & 24.6\%{\scriptsize$\pm$3.4} \\
\quad + calibrated threshold & \checkmark & 53.8\%{\scriptsize$\pm$2.3} & 5.5\%{\scriptsize$\pm$0.7} & 12.0\%{\scriptsize$\pm$3.8} \\
Bonferroni AND & \checkmark & 53.2\%{\scriptsize$\pm$3.9} & 8.2\%{\scriptsize$\pm$3.7} & 15.7\%{\scriptsize$\pm$5.3} \\
\quad + calibrated threshold & \checkmark & 55.3\%{\scriptsize$\pm$2.2} & 9.1\%{\scriptsize$\pm$3.3} & 13.0\%{\scriptsize$\pm$3.5} \\
\bottomrule
\end{tabular}\\[2pt]
{\footnotesize Mean${\pm}$std over the five calibration/test splits; all methods share the same test rollouts. \textbf{Cal.}: calibration subset required.}
\end{table}

\begin{table*}[t]
\caption{\textbf{Pre-execution screening baselines} on the extended pool ($N{=}555$).}
\label{tab:baseline_published}
\centering
\renewcommand{\arraystretch}{1.15}
\small
\begin{tabular*}{\textwidth}{@{\extracolsep{\fill}}lccccccc@{}}
\toprule
\textbf{Method} & \textbf{Cov@R${\le}$5\%}$\uparrow$ & \textbf{Risk$|$ex} & \textbf{FA}$\downarrow$ & \textbf{AUROC}$\uparrow$ & \textbf{AUGRC}$\downarrow$ & \textbf{Cov@$\theta$} & $p$ (DeLong) \\
\midrule
LR on slacks & 48.4\% & 9.4\%{\scriptsize$\pm$3.5} & 12.2\% & 0.961{\scriptsize$\pm$.008} & 0.098 & 56.2\% & 0.002 \\
LR on raw evidence (51-d) & 29.3\% & 10.1\%{\scriptsize$\pm$1.5} & 20.8\% & 0.934{\scriptsize$\pm$.009} & 0.105 & 51.0\% & $<$.001 \\
GBDT on raw evidence (51-d) & 19.8\% & 9.3\%{\scriptsize$\pm$3.5} & 50.3\% & 0.900{\scriptsize$\pm$.020} & 0.113 & 31.8\% & $<$.001 \\
OC-SVM~\cite{scholkopf2001estimating} & 39.3\% & 6.2\%{\scriptsize$\pm$1.2} & 15.5\% & 0.951{\scriptsize$\pm$.014} & 0.101 & 52.0\% & $<$.001 \\
Quantile AND & 53.1\% & 5.5\%{\scriptsize$\pm$0.7} & 12.0\% & 0.966{\scriptsize$\pm$.010} & 0.097 & 53.8\% & 0.027 \\
Bonferroni AND & 26.8\% & 9.1\%{\scriptsize$\pm$3.3} & 13.0\% & 0.939{\scriptsize$\pm$.029} & 0.104 & 55.3\% & $<$.001 \\
Isolation Forest~\cite{liu2008isolation} & 29.0\% & 19.4\%{\scriptsize$\pm$4.9} & 6.8\% & 0.918{\scriptsize$\pm$.013} & 0.109 & 67.3\% & $<$.001 \\
KNN-OOD~\cite{sun2022knnood} & 25.4\% & 10.0\%{\scriptsize$\pm$1.6} & 12.2\% & 0.941{\scriptsize$\pm$.012} & 0.103 & 56.5\% & $<$.001 \\
LOF~\cite{breunig2000lof} & 44.1\% & 9.7\%{\scriptsize$\pm$2.0} & 11.8\% & 0.949{\scriptsize$\pm$.006} & 0.102 & 56.5\% & $<$.001 \\
Deep Ensembles~\cite{lakshminarayanan2017simple} & 10.2\% & 16.3\%{\scriptsize$\pm$6.6} & 4.4\% & 0.828{\scriptsize$\pm$.140} & 0.131 & 66.5\% & $<$.001 \\
\midrule
\rowcolor{gray!15}
Ours ($\rho_\beta\ge0$) & \textbf{59.3\%} & 4.5\%{\scriptsize$\pm$0.2} & \textbf{2.5\%} & \textbf{0.982}{\scriptsize$\pm$.002} & \textbf{0.093} & 59.0\% & ref. \\
\bottomrule
\end{tabular*}\\[2pt]
{\footnotesize Ours uses its deployed threshold $\theta{=}0$; the other methods are calibrated at $\alpha{=}0.05$ (for both AND rules, see the \emph{+ calibrated threshold} rows of Table~\ref{tab:symmetric_gate}). All values except $p$ are means over the five splits (${\pm}$: standard deviation); $p$ is the median over the splits of the DeLong test against Ours, uncorrected. FA:~false-abort rate.}
\end{table*}

\section{Results}
\label{sec:results}

\subsection{The Composite Score Predicts Failure Before Motion}
\label{sec:results_prediction}

\paragraph{Combining the three checks}
AUROC measures how well a score ranks successful rollouts above failed ones. On the primary pool, the composite score has a mean AUROC of 0.969, compared with 0.594 for $s_P$, 0.709 for $s_F$, and 0.810 for $s_O$. The composite score therefore predicts failure better than any individual module slack does.

\begin{figure}[t]
\centering
\includegraphics[width=\columnwidth]{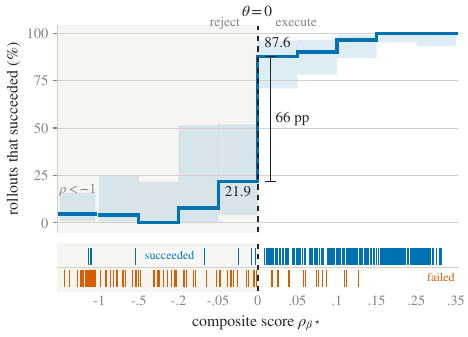}
\caption{\textbf{Empirical success rates by composite score on the primary pool ($N{=}451$).} Each step shows the mean success rate in one score interval across five test subsets. Blue shading spans the five 95\% Wilson confidence intervals. The score axis is nonlinear. Each mark below the plot represents one rollout.}
\label{fig:score_success}
\end{figure}

Fig.~\ref{fig:score_success} plots the success rate for rollouts grouped by score interval, with higher rates above zero than below zero.

\paragraph{Screening at the zero threshold}
At the deployed threshold $\theta{=}0$, PFO accepts 72.2\% of primary-pool rollouts. Among the accepted rollouts, 4.5\% fail, compared with 29.2\% when all rollouts are executed. The 95\% bootstrap interval for PFO's mean conditional risk is 2.4--6.7\%.

PFO obtains 97.2\% precision in simple scenes and 91.5\% in cluttered scenes, versus 71.7\% and 68.9\% under \emph{No screening} (Table~\ref{tab:main_success}).

\paragraph{Failure prediction across demonstrations and tasks}
We compute AUROC separately within groups of rollouts defined by demonstration index and by task. For each group with both successes and failures, we average AUROC over the five splits. The mean AUROCs are $0.971\pm0.018$ and $0.970\pm0.016$, respectively, with standard deviations taken across groups.

\begin{figure}[t]
\centering
\includegraphics[width=\linewidth]{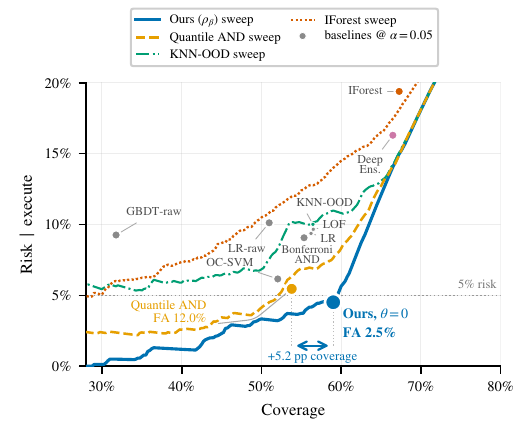}
\caption{\textbf{Risk--coverage trade-offs on the extended pool ($N{=}555$).} Curves show mean conditional risk at matched coverage levels across five test subsets. Dots show mean coverage and risk for PFO ($\theta{=}0$) and calibrated baselines ($\alpha{=}0.05$). The arrow marks the coverage difference between PFO and Quantile AND at these settings. FA denotes the false-abort rate.}
\label{fig:composite_risk_coverage}
\end{figure}

\paragraph{Risk--coverage trade-off}
On the extended pool, sweeping the threshold on $\rho$ traces how the fraction of rollouts accepted trades off against the failure rate among them (Fig.~\ref{fig:composite_risk_coverage}). The figure and Table~\ref{tab:baseline_published} compare PFO at its deployed threshold $\theta{=}0$ with the baselines calibrated at $\alpha{=}0.05$, and report conditional risk.

\paragraph{Baseline and ablation findings}
Table~\ref{tab:baseline_published} compares PFO with the screening baselines, and Table~\ref{tab:baseline_ablation} reports decision-rule and P-Parser decoder ablations.

Across the five calibration/test splits of the extended pool, the composite score obtains a mean AUROC of $0.982\pm0.002$ (Table~\ref{tab:baseline_published}). The additional phase-negative-control rollouts all have $\rho<0$ (maximum $-0.59$).

At $\theta{=}0$, the hard minimum requires all three module slacks to be nonnegative. On the extended pool, it has a conditional risk of 0.6\% but rejects 52.1\% of successful rollouts; PFO rejects 2.5\% at a conditional risk of 4.5\% (Table~\ref{tab:baseline_ablation}).

Varying $\beta$ in the final aggregation of the three module slacks changes AUROC by less than 0.01 but substantially affects coverage and the false-abort rate. Among primary-pool rollouts accepted by the deployed gate, 53\% have at least one negative module slack: a slightly negative slack is traded off against the other two rather than causing rejection (Sec.~\ref{sec:composition_theory}).

Taking the minimum of the boundary margin $\Delta$, the integrated precision $\bar{F}_{\mathrm{prec}}$, and the per-schema slacks $s_{O,k}$ gives 23.2\% coverage at 11.1\% conditional risk on the extended pool (Table~\ref{tab:baseline_ablation}).

The composite score obtains a higher AUROC than the arithmetic mean and the hard minimum do on all five splits ($0.982$ versus $0.967$ and $0.976$; Table~\ref{tab:baseline_ablation}). The \mbox{Worst-2} average (conditional value at risk, CVaR$_{2/3}$) has similar AUROC and coverage at a risk of at most 5\%. At $\theta{=}0$, it rejects 13.6\% of successful rollouts versus 2.5\% for $\rho_{\beta^\star}$, and its coverage is 7.7 percentage points lower (Table~\ref{tab:baseline_ablation}). Its conditional risk is 2.6\%, compared with 4.5\% for PFO. Near-identical AUROC therefore does not imply comparable behavior at $\theta{=}0$.

The composite score also obtains a higher AUROC than the supervised classifiers do: 0.961 for LR on the three module slacks, and 0.934 and 0.900 for LR and GBDT on the 51-dimensional evidence vector (Table~\ref{tab:baseline_published}). PFO's zero gate requires neither a fitted failure classifier nor an additional calibrated cutoff.

\afterpage{\begin{table*}[t]
\caption{\textbf{Ablation studies} ($N{=}555$).}
\label{tab:baseline_ablation}
\centering
\renewcommand{\arraystretch}{1.15}
\footnotesize
\begin{tabular}{llcccccc}
\toprule
\textbf{Category} & \textbf{Variant} & \textbf{Cov@R${\le}$5\%}$\uparrow$ & \textbf{Risk@0} & \textbf{FA@0}$\downarrow$ & \textbf{AUROC}$\uparrow$ & \textbf{AUGRC}$\downarrow$ & \textbf{Cov@0} \\
\midrule
\multirow{3}{*}{\textit{Design-choice ablations}} & No screening & -- & 42.2\%{\scriptsize$\pm$0.3} & -- & 0.500{\scriptsize$\pm$.000} & -- & 100.0\% \\
 & $\min(\Delta,\bar{F}_{\mathrm{prec}},\min_k s_{O,k})$ & 16.6\% & 11.1\%{\scriptsize$\pm$1.3} & 64.3\% & 0.867{\scriptsize$\pm$.005} & 0.121 & 23.2\% \\
 & Sub-slack AND (binary) & 26.4\% & 0.0\%{\scriptsize$\pm$0.0} & 54.4\% & 0.728{\scriptsize$\pm$.004} & 0.155 & 26.4\% \\
\midrule
\multirow{2}{*}{\textit{Non-conjunction aggregations}} & Mean ($\bar{s}$) & 48.6\% & 15.2\%{\scriptsize$\pm$0.5} & 1.2\% & 0.967{\scriptsize$\pm$.001} & 0.097 & 67.4\% \\
 & Median (2nd-worst) & 18.3\% & 21.0\%{\scriptsize$\pm$0.2} & \textbf{1.0\%} & 0.904{\scriptsize$\pm$.003} & 0.112 & 72.4\% \\
\midrule
\multirow{4}{*}{\textit{$\rho_\beta$ family ($\beta{=}1{\to}\infty$)}} & $\rho_{\beta{=}1}$ & 54.1\% & 11.5\%{\scriptsize$\pm$0.4} & 1.2\% & 0.977{\scriptsize$\pm$.001} & 0.095 & 64.6\% \\
 & $\rho_{\beta{=}5}$ (ours) & \textbf{59.3\%} & 4.5\%{\scriptsize$\pm$0.2} & 2.5\% & 0.982{\scriptsize$\pm$.002} & \textbf{0.093} & 59.0\% \\
 & $\rho_{\beta{=}10}$ & 56.0\% & 3.4\%{\scriptsize$\pm$0.3} & 17.0\% & 0.979{\scriptsize$\pm$.001} & 0.094 & 49.7\% \\
 & Hard $\min$ ($\beta{=}\infty$) & 53.1\% & 0.6\%{\scriptsize$\pm$0.3} & 52.1\% & 0.976{\scriptsize$\pm$.001} & 0.095 & 27.9\% \\
\midrule
\multirow{2}{*}{\textit{Other aggregations}} & Product ($\sum_i\log\operatorname{sigmoid}(s_i)$) & 52.2\% & -- & -- & 0.974{\scriptsize$\pm$.001} & 0.095 & -- \\
 & Worst-2 Avg (CVaR$_{2/3}$) & 59.0\% & 2.6\%{\scriptsize$\pm$0.4} & 13.6\% & \textbf{0.983}{\scriptsize$\pm$.002} & \textbf{0.093} & 51.3\% \\
\midrule
\multirow{3}{*}{\textit{P-Parser decoder ablation}} & Raw NN (no decoder) & 46.4\% & 3.7\%{\scriptsize$\pm$0.2} & 25.8\% & 0.948{\scriptsize$\pm$.001} & 0.102 & 44.6\% \\
 & HMM Viterbi & 41.1\% & 4.3\%{\scriptsize$\pm$0.3} & 35.4\% & 0.938{\scriptsize$\pm$.002} & 0.104 & 39.0\% \\
 & HSMM (ours) & \textbf{59.3\%} & 4.5\%{\scriptsize$\pm$0.2} & 2.5\% & 0.982{\scriptsize$\pm$.002} & \textbf{0.093} & 59.0\% \\
\bottomrule
\end{tabular}\\[2pt]
{\footnotesize All values are means over the five splits (${\pm}$: standard deviation). \emph{Sub-slack AND} applies the conjunction to P-Parser's sub-slacks. \emph{Lower:} P-Parser decoder variants; everything else unchanged. --: not applicable (\emph{No screening}) or omitted (\emph{Product} executes nothing at $\theta{=}0$).}
\end{table*}
}

\subsection{Where PFO Differs from Calibrated Rejection Rules}
\label{sec:results_interface}
PFO differs from the calibrated conjunction gates in two design choices. First, it applies one fixed threshold after continuous aggregation, so a slight module violation is traded off against the other two slacks rather than causing an automatic rejection. Second, after a rejection, it uses the continuous module slacks to compute the deployed weights and select a retry module. A conjunction reports which checks did not pass but does not order them. In the diagnostic evaluation, over half of the failures with a negative module slack violate more than one check (Sec.~\ref{sec:results_attribution}).

PFO's zero gate rejects 2.5\% of successful rollouts (Table~\ref{tab:symmetric_gate}). Quantile AND rejects 24.6\% of successful rollouts and Bonferroni AND rejects 15.7\%, at conditional risks of 3.5\% and 8.2\%, respectively. Calibrating the final cutoff of each rule reduces these rejection rates to 12.0\% and 13.0\%. With these calibrated cutoffs, their coverage is 5.2 and 3.7 percentage points lower than PFO's at the zero gate. Their conditional risks are 5.5\% and 9.1\%, compared with 4.5\% for PFO.

\subsection{Module-Level Diagnostics and Complementarity}
\label{sec:results_modules}
\label{sec:results_nonredundancy}

\paragraph{P-Parser: decoder ablation}
We compare the neural network's framewise predictions (Raw NN) with two decoders. The hidden Markov model (HMM) enforces the transition constraints. The HSMM also enforces minimum phase durations. On unseen tasks, the HSMM yields a higher $s_P$ than Raw NN (Wilcoxon $p<0.001$ in each split). On average, 64\% of demonstrations pass the phase check with the HSMM and 46\% with Raw NN. With $s_F$ and $s_O$ unchanged, replacing Raw NN with the HSMM increases coverage at $\theta{=}0$ from 44.6\% to 59.0\% and lowers the false-abort rate from 25.8\% to 2.5\%, while conditional risk changes from 3.7\% to 4.5\% (Table~\ref{tab:baseline_ablation}).

\begin{figure}[t]
\centering
\includegraphics[width=\columnwidth]{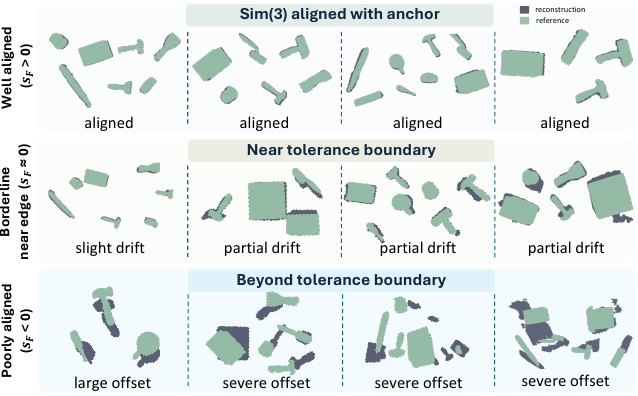}
\caption{\textbf{F-Linker alignment in the table plane.}
Each panel overlays the top-down projection of the reconstruction
(dark gray) and the foreground mask from the reference view (light green).
From top to bottom, the examples show increasing misalignment
and decreasing frame slack $s_F$.}
\label{fig:frame_alignment_quality}
\end{figure}

\paragraph{F-Linker: frame alignment quality}
For each task, we average the median integrated source-to-target precision $\bar{F}_{\mathrm{prec}}$ over the five test subsets of the extended pool. These values range from 0.899 to 0.920 and exceed the precision threshold of 0.90 on six of the seven tasks. Fig.~\ref{fig:frame_alignment_quality} shows representative alignments above, near, and below the F-Linker boundary.

\paragraph{O-Binder: binding violations}
On the primary pool, the mean fraction of rollouts with at least one negative binding margin $m_k$ ranges from 54\% to 85\% across tasks. This percentage includes any rollout in which at least one of the four binding checks fails in a contact phase. Differences between the object point clouds reconstructed from the demonstration and test scenes can reduce registration fitness or increase registration error. In cluttered scenes, similar objects can receive scores close enough to make the separation check fail. Registration from a poor initial pose can fail the fitness or error check. For some rejected rollouts, slack-directed re-binding finds an alternative object pose that allows successful execution (Sec.~\ref{sec:results_recovery}).

\paragraph{Complementarity across the three checks}
On average, 38.8\% of failed primary-pool rollouts have a negative object slack alone, 13.8\% a negative phase slack alone, and 9.0\% a negative frame slack alone. A further 37.7\% violate more than one check, and 0.7\% show no negative slack. No single check therefore replaces the other two.

\paragraph{Screening with two checks}
A positive phase slack can offset a slightly negative frame or object slack. Without the phase check, coverage falls in both settings (Table~\ref{tab:main_success}). Precision falls in simple scenes but rises in cluttered scenes. Omitting the frame check lowers precision at similar coverage. Omitting the object check raises coverage but lowers precision in both settings, with a larger drop in cluttered scenes (from 91.5\% to 76.0\%).

\subsection{Localization and Module Selection}
\label{sec:results_attribution}
We evaluate two rules for choosing one module from the three slacks. The first-violation rule chooses the first violated module in pipeline order and is used for diagnostic localization. The deployed weights (Algorithm~\ref{alg:PFO_main}) are derived from the sensitivity of the composite score to each module slack (Eq.~\eqref{eq:bottleneck_weights}) by clipping and masking, and are used for retry selection. Table~\ref{tab:attribution_confusion} compares both rules with the annotated failure stage on failed rollouts that have at least one negative module slack. To show what clipping and masking change, the table includes a third rule that chooses the module with the smallest raw slack.

\begin{table}[t]
\caption{Zero-threshold audit on the primary pool ($\theta{=}0$).}
\label{tab:main_success}
\centering
\renewcommand{\arraystretch}{1.3}
\small
\begin{tabularx}{\columnwidth}{@{}l *{4}{>{\centering\arraybackslash}X}@{}}
\toprule
& \multicolumn{2}{c}{\textbf{Precision (\%)}} & \multicolumn{2}{c}{\textbf{Coverage (\%)}} \\
\cmidrule(lr){2-3} \cmidrule(lr){4-5}
\textbf{Method} & \textit{Simple} & \textit{Clutt.} & \textit{Simple} & \textit{Clutt.} \\
\midrule
No screening & 71.7 & 68.9 & 100.0 & 100.0 \\
No phase check & 89.2 & 95.2 & 62.1 & 55.2 \\
No frame check & 93.1 & 85.9 & 71.7 & 70.8 \\
No object check & 88.4 & 76.0 & 80.3 & 90.7 \\
\midrule
\rowcolor{gray!12}
\textbf{PFO (ours)} & 97.2 & 91.5 & 73.4 & 69.7 \\
\bottomrule
\end{tabularx}\\[2pt]
{\footnotesize Coverage: percentage of rollouts accepted. Values are means over the five test subsets. Each two-check variant applies the same soft minimum ($\beta{=}5$) to the two remaining slacks. The primary pool contains 311 simple and 140 cluttered rollouts.}
\end{table}

\begin{table}[t]
\caption{\textbf{Three rules for choosing a module, compared with the failure-stage annotation} (379--382 failures with a negative module slack per diagnostic test subset).}
\label{tab:attribution_confusion}
\centering
\footnotesize
\renewcommand{\arraystretch}{1.12}
\setlength{\tabcolsep}{2pt}
\begin{tabular*}{\columnwidth}{@{\extracolsep{\fill}}lrccc@{\hspace{6pt}}ccc@{\hspace{6pt}}ccc@{}}
\toprule
\multirow{2}{*}{\shortstack{\textbf{Annotated}\\\textbf{stage}}} & \multirow{2}{*}{\shortstack{Mean\\$N$}} & \multicolumn{3}{c}{\shortstack{\textbf{First}\\\textbf{violation}}} & \multicolumn{3}{c}{\shortstack{\textbf{Deployed}\\\textbf{weights}}} & \multicolumn{3}{c}{\shortstack{\textbf{Raw-slack}\\\textbf{argmin}}} \\
\cmidrule(lr){3-5}\cmidrule(lr){6-8}\cmidrule(lr){9-11}
 & & P & F & O & P & F & O & P & F & O \\
\midrule
segmentation & 147.6 & 147.6 & 0 & 0 & 118.4 & 18.0 & 11.2 & 38.2 & 31.6 & 77.8 \\
alignment & 70.2 & 0 & 69.2 & 1.0 & 0 & 60.8 & 9.4 & 0 & 54.2 & 16.0 \\
grasp & 66.0 & 0 & 1.6 & 64.4 & 0 & 1.0 & 65.0 & 0 & 1.0 & 65.0 \\
use & 66.6 & 0 & 4.8 & 61.8 & 0 & 2.8 & 63.8 & 0 & 0.8 & 65.8 \\
release & 30.0 & 0 & 5.6 & 24.4 & 0 & 4.6 & 25.4 & 0 & 2.8 & 27.2 \\
\midrule
\multicolumn{2}{l}{Agreement} & \multicolumn{3}{c}{96.6\%} & \multicolumn{3}{c}{87.6\%} & \multicolumn{3}{c}{65.8\%} \\
\multicolumn{2}{l}{\quad single-violation} & \multicolumn{3}{c}{98.5\%} & \multicolumn{3}{c}{98.5\%} & \multicolumn{3}{c}{98.5\%} \\
\multicolumn{2}{l}{\quad multi-violation} & \multicolumn{3}{c}{94.8\%} & \multicolumn{3}{c}{77.4\%} & \multicolumn{3}{c}{35.0\%} \\
\bottomrule
\end{tabular*}\\[2pt]
{\footnotesize Counts and agreement rates are means over the five diagnostic test subsets. Deployed weights: clipped and masked (Alg.~\ref{alg:PFO_main}); raw-slack argmin: unclipped slacks. Segmentation, alignment, and grasp/use/release stages map to P-Parser, F-Linker, and O-Binder.}
\end{table}

\paragraph{Agreement with the annotated failure stage}
Agreement averages 96.6\% for the first-violation rule and 87.6\% for the deployed weights (Table~\ref{tab:attribution_confusion}), and changes little on the primary-pool subsets (94.1\% and 88.3\%). Without clipping and masking, agreement falls from 87.6\% to 65.8\%. All three rules select the same module on single-violation cases; on multi-violation cases, the first-violation rule matches the annotation most often. On the diagnostic subsets, the first-violation rule and the deployed weights choose the same module in 89.2\% of cases; in the remaining cases, the deployed weights select a downstream module (Sec.~\ref{sec:rationale_order}).

\begin{table}[t]
\caption{Effect of re-binding on the primary pool (top) and search efficiency on a common set of eligible rollouts (bottom).}
\label{tab:rebind_efficiency}
\centering
\footnotesize
\setlength{\tabcolsep}{4pt}
\begin{tabular*}{\columnwidth}{@{\extracolsep{\fill}}lcc@{}}
\toprule
\textbf{Primary pool} & \textbf{Coverage (\%)} & \textbf{Conditional risk (\%)} \\
\midrule
No screening & 100.0 & 29.2 \\
PFO & 72.2 & 4.5 \\
PFO with re-binding & 82.3 & 4.0 \\
\bottomrule
\end{tabular*}\\[4pt]
\begin{tabular*}{\columnwidth}{@{\extracolsep{\fill}}lcccc@{}}
\toprule
 & & \multicolumn{3}{c@{}}{\textbf{Pass rate (\%)}} \\
\cmidrule(l){3-5}
\textbf{Re-binding variant} & \textbf{Attempt} & \textbf{1.5\,s} & \textbf{3.1\,s} & \textbf{31\,s} \\
\midrule
\textbf{Slack-directed re-binding} & 0.62\,s & \textbf{79.6} & \textbf{79.6} & 79.6 \\
New random seeds, all roles & 3.1\,s & 0.0 & 54.5 & \textbf{81.5} \\
\midrule
New random seeds, smallest-margin role & 0.32\,s & 72.7 & 75.7 & 77.6 \\
Global registration~\cite{zhou2016fgr} & 0.17\,s & 68.0 & 68.0 & 68.0 \\
Bayesian initialization, registration fitness & 0.62\,s & 72.6 & 72.6 & 72.6 \\
Bayesian initialization, O-Binder sub-slacks & 0.66\,s & 76.1 & 76.1 & 76.1 \\
Initial poses, ranking value $\varphi$ & 0.62\,s & 74.9 & 74.9 & 74.9 \\
Initial poses, composite score $\rho$ & 0.62\,s & 76.5 & 76.5 & 76.5 \\
\bottomrule
\end{tabular*}\\[2pt]
{\footnotesize Percentages are means over five test subsets. The lower panel gives gate pass rates on the same 49--54 eligible rollouts per subset. The Attempt column gives the median time for one pass over the initial poses, one optimization or registration run, or one random restart. We use this median for each restart across all roles and measured times for the other methods.}
\end{table}

\subsection{Slack-Directed Recovery}
\label{sec:results_recovery}
\paragraph{Re-binding on the robot}
In the full primary pool, the deployed weights ranked O-Binder ahead of both P-Parser and F-Linker on 60 rejected rollouts. PFO found a new binding that passed the gate in 47 of these cases. All 47 resulting trajectories succeeded on the robot. Across the five test subsets, mean coverage rose from 72.2\% to 82.3\% and mean conditional risk changed from 4.5\% to 4.0\% (Table~\ref{tab:rebind_efficiency}, top). The 95\% Newcombe intervals for the change in risk together span $[-1.0, 0.5]$ percentage points. Re-binding took 0.83\,s per search on average, including searches that found no acceptable binding.

\paragraph{Retry selection}
Using the first violation to select the retry module would have triggered 50 searches and recovered 44 rollouts in the full primary pool. Of the three additional rollouts recovered with the deployed weights, the first violation occurred at F-Linker in two cases and at P-Parser in one. Under either rule, the gate accepted the same failed rollouts, with mean conditional risk rounding to 4.0\% for each.

\paragraph{Search efficiency}
We compare search methods on the same set of primary-pool rejections, regardless of which module PFO selected for retry. A rollout is eligible if $s_O<0$ and increasing $s_O$ alone could bring $\rho$ to zero. We measure how often each method finds a binding that passes the gate within a given time budget (Table~\ref{tab:rebind_efficiency}, bottom). Using slacks to score candidates improved the pass rate over registration scores for both Bayesian initialization~\cite{biggie2023boicp} (76.1\% versus 72.6\%) and a fixed set of initial poses (76.5\% versus 74.9\%). With a 3.1\,s budget, 79.6\% of eligible rollouts passed the gate after slack-directed re-binding. Rerunning O-Binder for all roles with new random seeds yielded a pass rate of 54.5\% at 3.1\,s and 81.5\% at 31\,s.

\subsection{Failure Analysis}
\label{sec:results_limits}

The following analyses use the deployed threshold $\theta{=}0$.

\paragraph{Accepted failures}
On average, 94.1\% of failed primary-pool rollouts accepted at $\theta{=}0$ have at least one negative module slack, and 82.1\% have exactly one; 5.9\% have none. Most accepted failures therefore pass the gate because of the finite-$\beta$ trade-off. The slacks show which pre-execution check was violated, but not whether the physical failure arose from that violation or from an execution-time disturbance.

\paragraph{Task-level variation}
On the primary pool, mean coverage ranges from 62\% to 78\% across the seven tasks. Poking has the highest conditional risk at 11.6\%, compared with a failure rate of 30.4\% without screening on the same task. In rolling and scrubbing, no accepted rollout failed.

\paragraph{Target-unavailable scenes}
In the 170 target-unavailable rollouts, any recorded execute decision is a false clear. At $\theta{=}0$, the gate rejects 164 of 170 rollouts (96.5\%). The six false clears have scores between 0.03 and 0.19. In all six, O-Binder bound a distractor whose geometry matches the demonstrated target. In five of the six, one module slack is slightly negative and the rollout passes the gate because of the finite-$\beta$ trade-off; in the remaining one, all three module slacks are positive.

\section{Discussion}
\label{sec:discussion}
PFO differs from a calibrated rejection rule both at the gate and after a rejection. Without a per-deployment calibration set, its zero gate rejects fewer successful rollouts than the calibrated conjunction gates do (Sec.~\ref{sec:results_interface}). After a rejection, the slacks select the module to retry and, for O-Binder, rank the re-binding candidates. Slack-directed re-binding raised primary-pool coverage on the robot by about ten percentage points, and none of the recovered rollouts failed (Sec.~\ref{sec:results_recovery}).

The choice of module determines what to retry. P-Parser computes $s_P$ once per demonstration, so changing the test scene leaves that score unchanged. When PFO selects P-Parser, we therefore recommend using a different demonstration. For F-Linker, the corresponding action is to re-estimate the transform between the reconstruction and the robot frame. For O-Binder, PFO searches for a new binding in the current scene.

The earliest failed check and the module worth retrying can differ (Sec.~\ref{sec:results_recovery}). Revising the object pose estimate shifts the demonstrated motion in the test scene while leaving the phase boundaries and frame transform unchanged. If the phase or frame slack is slightly negative, the improved binding can still raise the composite score enough for execution.

\subsection{Limitations}
\label{sec:limitations}

\textit{Screening and dataset scope.}
PFO evaluates the three pre-execution estimates for the seven tasks studied here. It does not screen disturbances that arise during execution, such as slip or force-control error, and it has no dedicated check for upstream scene-segmentation or reconstruction errors. O-Binder evaluates geometric feasibility but does not verify semantic target identity; the six false clears in target-unavailable scenes illustrate this limitation (Sec.~\ref{sec:results_limits}). The experiments use one Franka arm with a wrist-mounted camera; other robot platforms, longer task structures, and dynamic models of deformable interaction were not evaluated.

\textit{Threshold and interface assumptions.}
The module thresholds are fixed once for this task family, on the assumption that deployment data resemble the recorded rollouts in task and scene conditions. We do not evaluate these thresholds under distribution shift. PFO also requires the transfer pipeline to expose the phase, frame, and object estimates used by its checks.

\textit{Module and demonstration assumptions.}
P-Parser depends on informative classifier probabilities near contact boundaries. F-Linker assumes usable scene geometry and a sufficiently accurate fixed transform between the table and the robot base. O-Binder's feasibility checks do not replace a motion planner. The object pose must remain approximately constant during template extraction and before contact during replay (condition~(a) in Sec.~\ref{sec:problem_formulation}). Role assignment in the demonstration has no check of its own.

\textit{Recovery scope.}
Automatic retry is evaluated only for slack-directed re-binding at O-Binder. Switching to a different demonstration, re-linking, and coordinated multi-module recovery are not evaluated.

\section{Conclusion}
In object-centric replay, the estimates that determine the trajectory are fixed before the robot moves, and deviations observed after contact may indicate failure but do not reliably identify which estimate was wrong. PFO fills this gap by screening phase segmentation, frame alignment, and object binding before execution: each check returns a signed slack against its own boundary, and a soft minimum of the three slacks gates execution at zero. On 451 real-world Franka rollouts across seven multi-phase tasks, the composite score predicted failure before motion with a mean AUROC of 0.969. On average, the gate at the fixed zero threshold covered 72.2\% of the primary pool at 4.5\% conditional risk with no per-deployment calibration set. In the baseline comparison on the extended pool, the gate rejected 2.5\% of successful rollouts, versus 12.0\% and 13.0\% for calibrated conjunction gates. The score that gates execution is also used for recovery: the slacks select the module to retry, and the recomputed score ranks the re-binding candidates, so a rejection can start a test-time search. Slack-directed re-binding raised mean primary-pool coverage on the robot to 82.3\% at 4.0\% conditional risk. With a 3.1\,s budget, PFO found acceptable bindings for nearly as many rollouts as random restarts across all roles with a 31\,s budget. Thus, checking the estimates that determine the trajectory enables PFO to reject an instantiation, select the module to retry, and repair the instantiation before the robot moves.

\end{document}